\documentclass[pdflatex,sn-basic,Numbered]{sn-jnl}

\usepackage{graphicx}
\usepackage{amsmath,amssymb}
\usepackage{booktabs}
\usepackage{longtable}
\usepackage{array}
\usepackage{subcaption}
\usepackage{microtype}
\usepackage{xcolor}
\usepackage{comment}
\graphicspath{{figures/}}

\makeatletter
\let\table\tableorg
\let\endtable\endtableorg
\let\sidewaystable\sidewaystableorg
\let\endsidewaystable\endsidewaystableorg
\makeatother

\newif\ifGoldTokenIncludeSupplement
\GoldTokenIncludeSupplementtrue

\begin{document}

\title[GoldToken in trampoline gymnastics]{GoldToken: Routine-Level Assessment and Gold-Exemplar Retrieval in Trampoline Gymnastics}

\author[1,2]{\fnm{David} \sur{Ahmedt-Aristizabal}}
\author[1]{\fnm{Mohammad Ali} \sur{Armin}}
\author[1,2]{\fnm{Abdelwahed} \sur{Khamis}}
\author[1,2]{\fnm{L\'eo} \sur{Lebrat}}
\author[2]{\fnm{Clinton} \sur{Fookes}}
\author[2]{\fnm{Simon} \sur{Denman}}
\author[1]{\fnm{Lars} \sur{Petersson}}

\affil[1]{\orgname{CSIRO}, \country{Australia}}
\affil[2]{\orgname{Queensland University of Technology},  \country{Australia}}

\abstract{%
Action quality assessment (AQA) commonly estimates routine-level performance scores from video, but these scores do not identify individual movements that may warrant closer examination. In trampoline gymnastics, official total and execution scores provide routine-level supervision, while element-level deduction annotations are unavailable. We investigate what can be recovered from these scores and whether gold-exemplar comparisons can support the review of individual elements.
GoldToken automatically segments routines and extracts element-level motion descriptors. It separates a reference-free model trained to estimate official total scores from an element-review branch trained on routine-level execution marks. The review branch ranks elements by their deviations from reference memories organised by automatically estimated element classes, and retrieves comparison examples from training routines selected using execution-score rankings within the competition and round.
We evaluated 201 routines from 79 athletes using repeated athlete-grouped cross-validation, alongside a separate controlled synthetic study. Adding motion to routine content yielded a mean absolute error of 4.78 versus 4.97 points (95\% confidence interval for the paired difference: $-0.45$ to $0.06$), while reference comparisons provided no clear scoring advantage. Motion retained a modest adjusted association with execution, but selected element deviations showed no clear association with execution. In the synthetic study, quality rankings depended on the assumed feature--quality relationship and were similar with and without routine-score supervision.
GoldToken provides candidate elements and reference comparisons for further examination, but without element-level deduction labels, these outputs cannot be interpreted as verified execution errors, and their practical value for coaching remains to be established. 
\href{https://goldtoken.github.io/}{[\textbf{Project website}]}
}
\vspace{-0.3cm}

\maketitle

\section{Introduction}

In individual trampoline gymnastics, a complete routine contains ten consecutive elements. The total score combines difficulty, execution, time of flight and horizontal displacement, with penalties applied following explicit technical guidelines~\cite{fig_cop_2022}. These routine-level marks summarise performance, but do not identify individual mistakes in execution. To obtain finer detail in understanding performance, coaches use video analysis to revisit movements and compare performances that are otherwise difficult to assess in real time. Video feedback and self-modelling have also been shown to support skill learning in studies of young gymnasts and children learning trampoline skills~\cite{boyer2009,stemarie2011}. These findings motivate tools that organise video comparisons, though do not address whether automatic selections identify meaningful execution differences.

In computer vision, action quality assessment (AQA) estimates performance scores from video. Multitask approaches combine score prediction with action recognition and commentary generation~\cite{parmar2019mtlaqa}. Reference-based methods also use comparisons between performances: CoRe predicts relative scores between videos with shared attributes, such as action category and difficulty~\cite{yu2021core}; whereas FineDiving uses annotated action procedures to align query and exemplar performances~\cite{xu2022finediving}. 
Reference comparison is therefore an established AQA strategy. Recent gymnastics-specific work, such as FineGrade~\cite{li2026finegrade}, combines fine-grained action annotations with verified official difficulty, execution, neutral-deduction and total scores at the event level. However, these annotations do not provide verified execution deductions for individual elements. Accurate routine scores and fine-grained action
annotations therefore do not, by themselves, establish whether differences between individual elements reflect execution quality. Our focus is this distinction when supervision is available only at routine level and
elements are identified automatically.

\begin{figure*}[!t]
    \centering
    \includegraphics[width=0.9\linewidth]{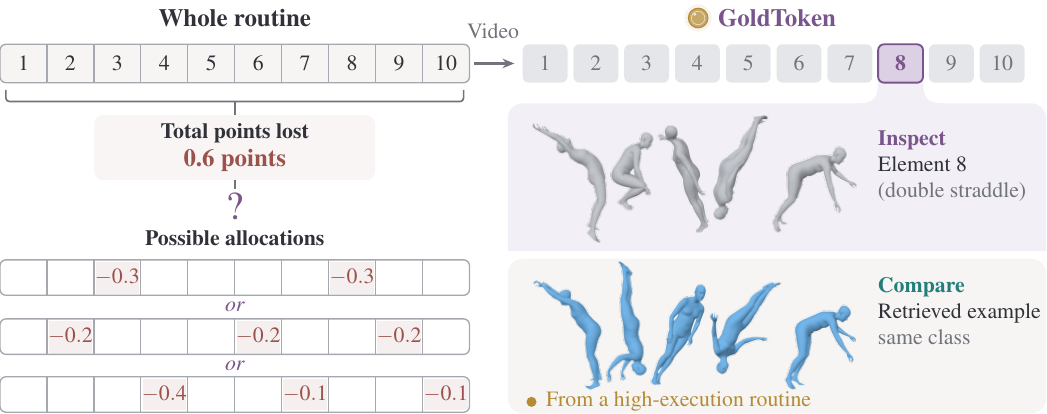}
    \caption{\textbf{One routine score, many possible explanations.} 
    A complete trampoline routine comprises ten consecutive aerial skills, called elements.
    The left panel illustrates how a hypothetical loss of 0.6 execution points could arise from different distributions of deductions across elements, which are not identified by the routine-level execution mark.
    The right panel illustrates how GoldToken uses video-derived motion descriptors and routine-level execution supervision to select elements for review and retrieve comparisons from high-execution training routines.
    Element~8 (double straddle) provides an example of this process.
    These comparisons support visual inspection \textit{but do not establish whether a selected element contains an execution fault}.
    }
    \vspace{-0.3cm}
    \label{fig:goldtoken_concept}
\end{figure*}

Trampoline-AQA provides public competition videos and routine-level annotations for examining this question~\cite{lin2025trampoline}. 
A high routine total may reflect completion, greater difficulty, better execution, or a combination of these factors. Selecting references by total score can therefore favour difficult routines without ensuring that their individual elements are well executed. 
Execution marks provide a more direct basis for reference selection, but they still summarise performance across an entire routine, without identifying which elements incurred deductions (Fig.~\ref{fig:goldtoken_concept}). Moreover, differences between the motion descriptors of a query element and a reference may arise from imperfect element classification, variations in movement style or camera viewpoint, and errors in motion reconstruction. Consequently, these comparisons can highlight elements for further examination, but their deviations cannot be reliably interpreted as execution errors.

We therefore ask: \emph{To what extent can routine-level score supervision support total-score estimation and gold-exemplar review of individual elements, and how do model design and errors in automatic element processing affect the interpretation of these outputs?}

GoldToken represents automatically segmented elements using compact motion descriptors, termed element tokens (Fig.~\ref{fig:overview}). The framework separates two tasks. A reference-free branch estimates official total scores from routine content and motion. An element-review branch learns from routine-level execution scores, ranks elements by their deviations from reference groups, and retrieves similar exemplars. 
Gold-exemplar memories contain elements from training routines selected using execution-score rankings within competition and round. The selected elements are then pooled into reference memories organised by automatically estimated coarse element class, allowing retrieval across competitions and rounds.
Final-score-only and alternative reference-selection variants remain comparison conditions.
The framework also reports prediction intervals for routine scores. A separate rule withholds element review when the analysed element count is inconsistent with a complete routine, or the motion descriptors differ markedly from the training data. Our evaluation uses 201 routines from 79 athletes across four international competitions, with athletes separated between training and testing.
The study makes three contributions:
\begin{enumerate}
    \item A video-analysis framework that separates total-score estimation from gold-exemplar retrieval for element review, allowing the two outputs to be evaluated independently.
    \item An analysis of the roles of routine content, motion, and reference selection in public trampoline videos, including sensitivity to scoring conditions and automatic element recognition.
    \item Complementary diagnostics comprising a separate synthetic study of element-quality recovery and real-data checks of selection stability, prediction intervals, and sensitivity to processing errors.
\end{enumerate}

\section{Materials and Methods}
\label{sec:methods}

\subsection{Study design and dataset}
\label{sec:data}

We used Trampoline-AQA, a public dataset of competition videos and routine-level annotations~\citep{lin2025trampoline}. Of the 206 available routines, 201 produced at least one automatically parsed element and were included. 
The five excluded routines were from the women's competition at the Hangzhou 2022 Asian Games, where the parser detected at most one flight per routine. 
Reported performance is therefore conditional on obtaining at least one parsed element.
The analysed sample comprised 95 women's and 106 men's routines performed by 79 athletes from 28 nations. It covered qualification rounds and finals at the Buenos Aires 2018 Youth Olympic Games, Tokyo 2020 Olympic Games, Hangzhou 2022 Asian Games, and Paris 2024 Olympic Games. Each routine was analysed from a single broadcast view. The video files analysed in this study were 1920 $\times$ 1080 pixels at 25 frames per second. The dataset labels a single primary view for every routine and records no camera position, so viewpoint could not be examined as a factor.
Table~\ref{tab:data} summarises the sample.
We matched each routine to the official competition results, including difficulty, execution, time of flight, horizontal displacement, penalties and total score. All 201 execution marks agreed with the official records. Three stored totals differed and were replaced by the official values throughout the analysis.
Official records identified 163 complete routines with ten credited elements and 38 interrupted routines with two to nine elements. Official counts were used for evaluation and explicitly identified diagnostic comparisons; they were not inputs to the main video-based models.

\begin{table}[!t]
\centering
\caption{Analysed routines by competition and round. YOG, Youth Olympic Games; OG, Olympic Games; AG, Asian Games. Completion is defined by the official count of ten elements. Athletes are counted once within each row, but may appear in several rounds or competitions. The final row reports the 79 distinct athletes.}
\label{tab:data}
\small
\resizebox{0.85\textwidth}{!}{%
\begin{tabular}{llrrrrrr}
\toprule
Competition & Round & Routines & Women & Men & Complete & Interrupted & Athletes \\
\midrule
Buenos Aires 2018 (YOG) & Final & 16 & 8 & 8 & 15 & 1 & 16 \\
Tokyo 2020 (OG) & Qualification 1 & 32 & 16 & 16 & 29 & 3 & 32 \\
 & Qualification 2 & 32 & 16 & 16 & 21 & 11 & 32 \\
 & Final & 16 & 8 & 8 & 15 & 1 & 16 \\
Hangzhou 2022 (AG) & Qualification 1 & 16 & 6 & 10 & 12 & 4 & 16 \\
 & Final & 11 & 3 & 8 & 9 & 2 & 11 \\
Paris 2024 (OG) & Qualification 1 & 32 & 16 & 16 & 26 & 6 & 32 \\
 & Qualification 2 & 30 & 14 & 16 & 22 & 8 & 30 \\
 & Final & 16 & 8 & 8 & 14 & 2 & 16 \\
\midrule
All &  & 201 & 95 & 106 & 163 & 38 & 79 \\
\bottomrule
\end{tabular}

}
\end{table}

\subsection{Scoring context and available supervision}
\label{sec:scoring}

For individual trampoline, the total score is
\vspace{-0.2cm}
\begin{equation}
Y = D + E + T + H - P,
\label{eq:official_total}
\end{equation}
where $D$ is difficulty, $E$ is execution, $T$ is time of flight, $H$ is horizontal displacement, and $P$ denotes penalties~\cite{fig_cop_2022}. The records used here provide execution marks for whole routines, without element-level labels. Interrupted routines receive credit for fewer elements, affecting several score components. Total-score prediction therefore depends on routine completion, content, and execution.
Scoring conditions also varied across rounds. Under the earlier Code of Points, the first qualification routine had special requirements and only selected elements contributed to difficulty~\cite{fig_cop_2017}. This applied to the first qualification round at Tokyo 2020. Competition and round were consequently included as context variables, and execution-based reference selection was performed within each competition and round.
GoldToken uses routine-level score supervision: the score-estimation branch learns the official total, while the element-review branch learns the official execution mark. Element boundaries and coarse classes are estimated automatically. Neither branch uses manual element-quality annotations.

\begin{figure*}
\centering
\includegraphics[width=1\textwidth]{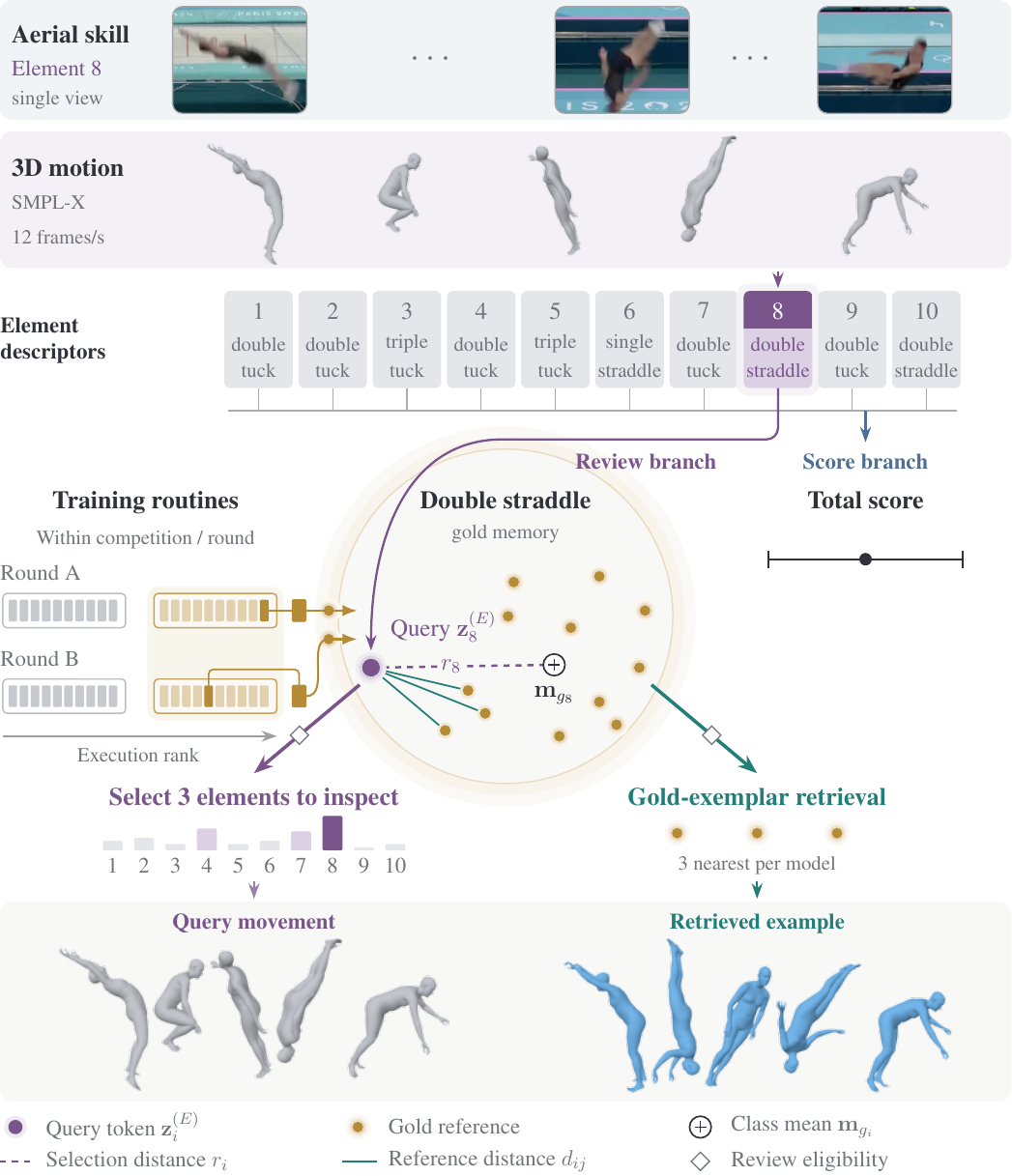}
\caption{\textbf{GoldToken predicts a routine’s score and identifies movements for review.} Video is converted into 3D motion and element descriptors; element 8 (double straddle) illustrates the process. The score branch predicts the total and its uncertainty. The review branch selects three elements that differ most from their class’s gold-reference average, then retrieves similar examples from high-execution training routines. Five models combine their results. The bottom sequences support visual inspection, without frame alignment or automatic fault diagnosis. Diamonds indicate review eligibility.}
\label{fig:overview}
\end{figure*}

\subsection{Automatic element extraction and motion representation}
\label{sec:tokens}

Fig.~\ref{fig:overview} summarises the pipeline. The athlete was tracked through each video, and PromptHMR~\citep{wang2025prompthmr} reconstructed body motion using the SMPL-X model~\citep{pavlakos2019smplx}. The motion-analysis stream was sampled at 12 frames per second. An automatic parser identified elements and estimated rotation and body position. Bed contacts were detected as local maxima of the vertical image position of the tracked athlete's bounding box, and the intervals between consecutive contacts were considered flights. A flight counted as an element when the body's net somersault rotation, measured from the 12-frame-per-second orientation, reached 0.45 turns; the routine was the contiguous run of such flights, which excludes preparatory jumps and the out-bounce. Each element spanned from two frames before its take-off to two frames before the next take-off. Its first and last three frames were labelled take-off and landing, and the frames between them formed the flight phase.
Somersaults and twists were counted using orientation measurements at the video's native frame rate. For this, PromptHMR was run a second time on every frame of the 25-frames-per-second source videos, and each flight was mapped onto these frames by time. The sequence of 3D body orientations was smoothed using a rotation-aware filter; somersaults were counted as the winding number of the body's long axis in its main rotation plane, and twists as the accumulated rotation about the long axis. Counts were rounded to quarter somersaults and half twists, and the sign of the somersault rotation gave the direction. Body position was estimated from hip and knee angles during flight, at its most flexed frame: straddle when the hip angle was below 135$^{\circ}$ and the angle between the thighs above 45$^{\circ}$; otherwise tuck when both hip and knee angles were below 135$^{\circ}$, pike when only the hip angle was below 135$^{\circ}$, and straight in all other cases.

Coarse class labels were formed by combining estimated somersault count with body position: tuck, pike, straight or straddle. The approximate tariff of an element was 0.1 points per quarter somersault plus 0.1 per half twist, with 0.1 added for each somersault beyond the first in pike or straight elements of two or more somersaults, a simplified form of the Code of Points tariff. Twist count therefore entered the tariff, but neither twist count nor direction entered the coarse class, with 15 such classes considered in the analysed data. These classes therefore do not identify complete F{\'e}d{\'e}ration Internationale de Gymnastique (FIG) skills, and were not checked against competition cards. A predicted straddle somersault, for example, may reflect leg separation or a parsing error.
The parser identified 1799 elements across the dataset, of which 1732 had usable motion descriptors. For 67 elements, the automatically detected intervals were too short to contain any flight-phase frames
after separating the take-off and landing phases. Consequently, motion descriptors could not be computed for these elements. Fifty-three routines contained at least one such element. Throughout the paper, \emph{parsed elements} contribute to routine-content counts, while
\emph{analysed elements} have motion descriptors available for modelling.
We considered 36 candidate representations containing 4--40 measurements per element. Five feature families described engineered kinematics, body orientation, joint positions during flight, frequency summaries of motion, and engineered measurements combined with body posture. Examples included estimated height, horizontal displacement, duration, joint angles and rotation.
The candidate representations and their preprocessing procedures are described in Supplementary Section~\ref{sec:s_features}. All data-dependent transformations, including feature standardisation, skill-specific adjustments and principal-component analysis, were fitted using the corresponding training partition.

Of the 36 candidate representations, 30 were derived from five engineered and pose-based feature sources, each reduced to 4, 8 or 16 principal components, with or without an adjustment for parsed skill identity. This adjustment used ordinary least-squares regression to remove the fitted skill-specific mean from each
measurement before principal-component analysis. Skill identity was defined by somersault direction, quarter somersault count, half-twist count and body position. The remaining six candidates comprised two engineered-feature representations (with and without the skill adjustment) and four frequency-based
representations.
Let $\widetilde{\mathbf{x}}_i$ denote the measurements of element $i$, standardised using the fitting elements. Every representation was then centred on the coarse class, $\mathbf{u}_i=\widetilde{\mathbf{x}}_i-
\boldsymbol{\mu}_{g_i}$, where $g_i$ is the predicted coarse class, and
$\boldsymbol{\mu}_g=
(\sum_{i\in g}\widetilde{\mathbf{x}}_i+
\kappa\,\bar{\mathbf{x}})/(n_g+\kappa)$
with $\kappa=5$ is the mean of the $n_g$ fitting elements of class $g$, shrunk towards the overall mean $\bar{\mathbf{x}}$ of the fitting elements.
A class without fitting elements takes
$\bar{\mathbf{x}}$.

A supervised projection compressed these measurements into an element token. Let $t_{v(i)}$ be the training target of the routine containing element $i$, and let $\bar{t}$ denote the mean of the target over the fitting routines, each routine counted once rather than once per element. With $n$ fitting elements, we formed
\vspace{-0.2cm}
\begin{equation}
\mathbf{C}
=
\frac{1}{n}\sum_{i=1}^{n}
\mathbf{u}_i\mathbf{u}_i^\top,
\qquad
\mathbf{M}
=
\frac{1}{n}\sum_{i=1}^{n}
(t_{v(i)}-\bar{t})
\mathbf{u}_i\mathbf{u}_i^\top.
\label{eq:projection_matrices}
\end{equation}
The projection directions satisfy
\vspace{-0.2cm}
\begin{equation}
\mathbf{M}\mathbf{p}_j
=
\lambda_j\mathbf{C}_{\epsilon}\mathbf{p}_j,
\qquad
\mathbf{z}_i
=
\mathbf{P}^\top\mathbf{u}_i,
\label{eq:token_projection}
\end{equation}
where the columns of $\mathbf{P}$ are the eigenvectors with the smallest eigenvalues. The regularised matrix $\mathbf{C}_{\epsilon}=\mathbf{C}+\epsilon\,\mathrm{tr}(\mathbf{C})\,\mathbf{I}/d$, with $\epsilon=10^{-3}$ and $d$ the number of measurements, keeps the problem well posed when measurements are collinear or constant, and the eigenvectors are scaled so that $\mathbf{P}^\top\mathbf{C}_{\epsilon}\mathbf{P}=\mathbf{I}$. 
The number of retained dimensions (three, five or eight) was selected through athlete-grouped inner validation, minimising prediction MAE for the corresponding
routine-level target (Section \ref{sec:evaluation}).
This construction favours directions whose squared deviations are associated with lower routine-level targets. It uses the same routine target for all elements belonging to that routine, without assigning an element-level quality label. Separate projections used official totals for score estimation and official execution marks for element review.
All learned scaling, centring, dimensionality reduction and projection steps were fitted within the relevant training partition.

\subsection{Routine-level score estimation}
\label{sec:score_model}

The routine-content descriptor $\mathbf{c}_v$ contains the parsed element count, counts of each coarse class and the summed approximate difficulty tariff. It also includes competition, round and the women's or men's competition category. These counts use all parsed elements, including those without usable motion descriptors.
Let $N_v$ be the number of analysed elements in routine $v$, and let $\mathbf{z}^{(Y)}_i$ be a token obtained from the total-score-supervised projection. The estimator combines routine content with the sum and mean of its tokens:
\begin{equation}
\widehat{Y}_v =
b_Y + \mathbf{w}_Y^\top
\left[
\mathbf{c}_v;
\sum_{i=1}^{N_v}\mathbf{z}^{(Y)}_i;
\frac{1}{N_v}\sum_{i=1}^{N_v}\mathbf{z}^{(Y)}_i
\right].
\label{eq:total_prediction}
\end{equation}
Coefficients were fitted by ridge regression~\citep{hoerl1970}. This estimator uses no reference comparisons. A content-only ridge model assesses the additional information carried by motion.
The reference-free configuration was selected after examining the component comparisons. Its adoption as the framework's score estimator was therefore an exploratory decision.
All 201 routines had at least one analysed element, so $N_v\geq1$ in Equation~(\ref{eq:total_prediction}). The simulated removal of elements in Section~\ref{sec:diagnostics} also kept at least one analysed element per routine.

\subsection{Gold-exemplar retrieval for element review}
\label{sec:review_model}

The review branch uses tokens $\mathbf{z}^{(E)}_i$ learned from routine-level execution marks. 
Each training routine received the percentile rank of its execution mark within its competition and round. For candidate reference fractions of 20\%, 30\% and 40\%, the selection cutoff was respectively the 80th, 70th or 60th percentile of these ranks pooled across all training routines.
Routines at or above the cutoff supplied reference elements. The reference fraction was selected through the inner-validation procedure described in Section~\ref{sec:evaluation} and applied to the final review branch.
The selected routines were then pooled: the memories are organised by coarse class only, so a query element is compared with, and retrieves, reference elements from any competition and round in the training data, but never from a test athlete. 
For coarse class $g$, the gold memory $\mathcal{M}_g$ contains the corresponding tokens from these routines, with mean $\mathbf{m}_g$.
For an element assigned to class $g_i$, its deviation vector and magnitude are
\vspace{-0.2cm}
\begin{equation}
\boldsymbol{\Delta}_i =
\mathbf{z}_i^{(E)} - \mathbf{m}_{g_i},
\qquad
r_i = \lVert \boldsymbol{\Delta}_i \rVert_2,
\label{eq:review_deviation}
\end{equation}
If a class has no reference elements, the pooled reference memory is used: its mean replaces $\mathbf{m}_g$ and retrieval searches all reference elements.
A ridge model estimates routine execution from routine content, the sum and mean of the deviation vectors, and the summed deviation magnitudes within each class. This routine-level objective determines the representation and model settings. Element selection uses deviation magnitude, which is neither an estimated deduction nor a signed contribution to the predicted score.
For a single model, the three elements with the largest magnitudes are selected. Exemplars are retrieved by Euclidean distance between the query token and entries in its reference memory.
The final element-review ensemble combines five models, each fitted using four-fifths of the outer-training athletes. These subsets came from an athlete-grouped five-fold split of the outer-training athletes, stratified by completion, and each model repeated the selection of representation and settings (Section~\ref{sec:evaluation}) on its own subset. Each model's magnitudes are divided by its mean magnitude over training elements, then averaged across models. The three largest averaged values determine the elements selected for review, with ties broken by element order.
For each selected element, the models also rank their three nearest references. These lists are combined using a Borda count: a model's first, second and third references receive 3, 2 and 1 points. A reference is identified by its routine and element number, which are the same in all five models because they index the same parsed elements. A reference that is not among a model's three nearest, including one outside that model's memory, receives no points from that model.
Points are summed over the five models, and the three highest-ranked references are retained, with ties broken by their original order in the dataset (routine index, followed by element number).
This combines reference identities across models without directly comparing distances from different learned representations.
Here, ``gold'' denotes selection from routines with high execution marks; it does not certify the execution of every reference element.

\subsection{Training, model selection and comparison conditions}
\label{sec:evaluation}

Evaluation used five-fold cross-validation grouped by athlete, repeated five times with different groupings (random seeds and split identifiers in Supplementary Section~\ref{sec:s_evaluation}). Complete and interrupted routines were balanced across folds. Each routine received five test predictions, each from a model trained without that athlete's routines. Competition and camera-source independence were not enforced.
Within each outer training set, three-fold athlete-grouped validation selected the motion representation and model settings using mean absolute error (MAE) on the relevant target: total score or execution mark. Representation selection initially used six learned motion groups, a 30\% reference fraction and five projection dimensions. Subsequent selection considered four, six or eight groups, reference fractions of 20\%, 30\% or 40\%, and projection dimensions of three, five or eight. Ridge penalties were selected from 13 candidates by leave-one-out validation on training routines; this penalty-selection step was not grouped by athlete.
Matched component comparisons reused the representation and settings selected for the full reference model. They therefore assess component changes under shared settings, rather than the best independently optimised version of every comparator. Total-score comparisons included:
i) routine content alone; ii) routine content and motion, without references; iii) routine content and reference deviations, using learned motion groups and references selected by total score; and iv) variants using content-adjusted reference selection, coarse element classes, random references or one pooled memory.

For content-adjusted selection, the training routines were divided into five athlete-grouped folds. Each routine received a content-only prediction from
a ridge model fitted on the other four folds. Reference routines were then ranked by the difference between their official total and this out-of-fold prediction.
Random-reference comparisons filled each group's memory with randomly drawn training elements, as many as the score-based rule would have selected for that group. 
The pooled-memory comparison used a shared reference memory instead of separate memories for element groups.
Learned motion groups were formed by clustering training tokens, followed by balanced assignment and temporal smoothing. These groups describe clusters of whole-element descriptors, not verified phases within an element. The coarse-class comparator instead used the automatically estimated somersault-count and body-position categories.
Review comparisons used total-score supervision with references selected by totals, and execution-score supervision with references selected by totals, randomly, or by execution marks within competition and round. Single-model and five-model outputs were compared.

Every fitted step used only the routines of the corresponding training partition. Standardisation, removal of per-skill means, principal components, class means, projections, motion groups, reference selection and memories, ridge readouts, novelty thresholds and interval quantiles were fitted on the inner-fit routines during selection, and on the outer-training routines, or their proper-training and ensemble subsets, for the final fit (Supplementary Table~\ref{tab:s_fitting}). 
For the review branch, the motion representation and model settings were selected through inner validation using a learned-group model trained on execution marks, with references selected by total score. The selected representation and
applicable settings were then used in the final review configuration, which employed coarse-class memories and execution-based reference selection. These settings were not independently optimised for the final review configuration.
The parser and routine-content counts involve no fitting; the parser's fixed rules were developed on the same broadcast videos without using the scores. The search for the ridge penalty is the only model-selection step that was not
grouped by athlete.

A separate diagnostic supplied official element count and completion status, first alone and then alongside each model's usual inputs. This assessed the effect of element-count errors using information unavailable to the main video-based system.
%
%
The configuration and choice of score estimator were refined after examining analyses of the same dataset. Each outer test fold contains athletes excluded from model fitting, but these development choices were not evaluated on a separate, untouched dataset. This also applies to the pool of 36 candidate representations, which was assembled in earlier work that compared features partly by how well they separated elements of high- and low-execution routines in these data; the nested selection chooses among the candidates within each fold, but the pool itself is not independent of the scores. 
Supplementary Section~\ref{sec:s_provenance} provides further details on the exploratory development of the pipeline and its implications for interpreting the evaluation results.

\subsection{Prediction intervals and availability of element review}
\label{sec:reliability}

Nominal 90\% score intervals used split conformal prediction~\citep{lei2018,angelopoulos2023}. Within each outer training split, two-thirds of the athletes were used to fit the interval estimator, and one-third were used to obtain calibration errors. The calibration third was one fold of an athlete-grouped three-fold split of the outer-training athletes, stratified by completion. The whole procedure of Section~\ref{sec:evaluation}, including the choice of representation, settings and ridge penalties, was repeated on the proper-training athletes alone; the calibration athletes contributed only their absolute errors and were not used for fitting or selection. 
Calibration errors were grouped by the number of analysed elements: ten or more versus fewer than ten. Although an official trampoline routine contains at most ten elements, the automatic parser could overestimate this count, resulting in more than ten analysed elements.
For calibration group $g$, the interval was
\vspace{-0.2cm}
\begin{equation}
\mathcal{I}_{0.90}(v)
=
[\widehat{Y}_v-q_g,\ \widehat{Y}_v+q_g],
\label{eq:prediction_interval}
\end{equation}
where $q_g$ is the $\lceil0.90(n_g+1)\rceil$-th smallest absolute error among the $n_g$ calibration routines. 
Groups with fewer than nine calibration routines used the pooled calibration value, as nine is the minimum sample size for a finite 90\% split-conformal quantile under this rule. In the official-count diagnostic, groups instead followed official completion status.
Coverage and width were evaluated on held-out athletes. Split conformal coverage is guaranteed when calibration and test routines are exchangeable. Calibration and test athletes were disjoint, but routines of the same athlete are correlated, the folds were stratified by completion, and the calibration groups were small (on average 24 routines with at least ten analysed elements and 29 with fewer per fold). The nominal level is therefore approximate, and coverage was measured on held-out athletes with athlete-bootstrap confidence intervals. Point-prediction errors from this experiment are reported separately because fewer athletes were used for fitting than in the main score-estimation evaluation.
The pooled-calibration comparator used one calibration-error distribution without separating routines by analysed element count. 
A training-group mean baseline replaced the fitted score estimator with group-specific mean training totals and calibrated errors around those predictions. 
We also evaluated a quantile-based interval comparator: conformalised quantile regression with gradient-boosted quantile models of the total, using the score estimate, the mean deviation from the references, and the novelty score as inputs, fitted on the proper-training routines and conformalised on the calibration routines.

Element review follows a separate rule. It is displayed only when exactly ten elements have usable descriptors and at least three of the five review models pass a novelty check.
For each model, token coordinates are centred and scaled using the mean and standard deviation of all its fitting tokens. Element novelty is the Euclidean distance from the training centre in these standardised coordinates, and routine novelty is the mean of its element distances. The threshold is the 95th percentile of routine novelty among outer-training athletes excluded from fitting that ensemble member.
Novelty is measured against the full training representation, not only the gold memory. Routines failing the review rule still receive a score estimate and interval, but element selections and exemplar comparisons are withheld. Passing this rule does not establish that a selected element contains an execution error.

\subsection{Outcome measures and statistical analysis}
\label{sec:statistics}

Score estimation was evaluated using MAE, root mean squared error (RMSE) and Spearman's rank correlation ($\rho$). Metrics are reported as mean and standard deviation across the five cross-validation repeats. The 25 test folds were not treated as independent repetitions.
For paired MAE comparisons, each routine's absolute errors were averaged across repeats before calculating differences between models. Confidence intervals used 2000 bootstrap resamples of athletes, retaining each athlete's routines and repeated predictions together~\cite{efron1993}.
Five contrasts compared the learned-group reference model with the content-only model, reference-free motion model, and the content-adjusted, coarse-class and random-reference variants.
Two-sided bootstrap tail probabilities were adjusted using Holm's method~\cite{holm1979}, separately for all routines and complete routines only. A reference margin of 0.25 score points, approximately half the median gap between consecutive complete routines in the competition finals, helped interpret effect sizes. This was an interpretive reference, not a formal equivalence criterion. The later choice of the reference-free model as the framework's score estimator was exploratory.

To examine execution information in the total-score model, its motion contribution was defined as its prediction minus the content-only prediction. Partial Spearman correlations with official execution marks were calculated on complete routines, adjusting for the content-only prediction and, in further analyses, difficulty and scoring conditions.
The primary element-review analysis used complete routines that met the review criteria. We correlated the summed deviations of the three selected elements with routine execution marks, adjusting for difficulty and competition round.
Associations were examined within individual test folds and after averaging each routine's outputs across repeats. Within-fold correlations were averaged across the 25 folds. Because folds contained few routines per round, their scoring-condition adjustment used an indicator for Tokyo's first qualification round. Analyses of averaged outputs used competition and round. These summaries differ in both aggregation and adjustment and are reported separately, with athlete-bootstrap confidence intervals.

Review checks examined reference-source competitions and score percentiles, selection frequencies by element position and class, and selection of the last analysed element in interrupted routines. Agreement between learned motion groups and automatic coarse classes was summarised using normalised mutual information and same-class retrieval frequency. 

Selection stability was measured using the mean pairwise Jaccard overlap of the three selected elements across five repeats (ten pairs per routine). The chance baseline was the expected overlap of two independent random selections of three elements without replacement, accounting for each routine's number of analysed elements. For the positional diagnostic, the chance probability of selecting the last analysed element was $3/n$, where $n$ is the number of analysed elements. The chance-adjusted difference compared interrupted and complete routines after subtracting this probability. Both analyses included the 186 routines with at least four analysed elements; confidence intervals used athlete bootstrap.

Automatic element counts were compared with official counts. For complete routines with ten parsed elements, we compared the approximate difficulty tariff with official difficulty and the flight-time proxy with official time of flight. The tariff analysis excluded Tokyo's first qualification round because its difficulty-scoring rules differed. The flight-time proxy sums intervals between detected bed contacts and can include contact time. Agreement was assessed using Bland--Altman analysis~\cite{bland1986}, with a pre-specified tolerance of $\pm0.5$ s for the flight-time limits of agreement.

Pearson correlations described associations among official score components and between totals and official element counts.

\subsection{Controlled synthetic diagnostics and simulated pipeline errors}
\label{sec:diagnostics}

This controlled experiment was intended to examine the information available for recovering hidden element quality under specified generating assumptions,
rather than to reproduce or validate the GoldToken element-review algorithm.
The synthetic study examined a simplified problem in which element features, hidden qualities and aggregate routine scores were generated directly. It was separate from the competition-video pipeline and did not test video reconstruction or the revised review ensemble.
Hidden element qualities were withheld from the score-supervised estimator and used to evaluate its quality rankings. Each generated dataset had a bank of $N$ element types. Type $m$ has a difficulty $D_m\sim U(0,10)$, known to every model, and a hidden centroid $\boldsymbol{\mu}_m\sim U([0.15,0.85]^5)$ in a five-dimensional feature space. A routine draws a performer class $c$ (low, medium or high, each with probability one third), a length $L$, and $L$ element types uniformly with replacement. Each element $i$ then receives a hidden quality and observed features,
\vspace{-0.2cm}
\begin{equation}
q_i\sim\mathrm{Beta}\big(\bar{q}_c\kappa_c,\,(1-\bar{q}_c)\kappa_c\big),\qquad
\mathbf{f}_i=\mathrm{clip}_{[0,1]}\!\big(\boldsymbol{\mu}_{m_i}+\sigma_0e^{-\beta q_i}\boldsymbol{\varepsilon}_i\big),\quad \boldsymbol{\varepsilon}_i\sim\mathcal{N}(\mathbf{0},\mathbf{I}_5),
\label{eq:synthetic_generator}
\end{equation}
with $(\bar{q}_c,\kappa_c)$ equal to $(0.30,12)$, $(0.55,4)$ and $(0.85,25)$ for the three classes and $\sigma_0=0.45$. Better elements therefore lie closer to their type centroid, and $\beta$ is the feature--quality coupling: at $\beta=0$ the features carry no information on quality. The routine score is the difficulty-weighted mean quality on a 1--10 scale, rounded to an integer,
\vspace{-0.2cm}
\begin{equation}
S_r=\mathrm{clip}_{[1,10]}\Big(\mathrm{round}\Big(10\,\frac{\sum_{i\in r}D_{m_i}q_i}{\sum_{i\in r}D_{m_i}}\Big)\Big).
\label{eq:synthetic_score}
\end{equation}

The analytic estimator uses the training features, element types, difficulties and routine scores, never the qualities. It estimates each type centroid $\hat{\boldsymbol{\mu}}_m$ as a trimmed mean of the type's training features, shrunk towards the overall mean with a weight of five elements, and computes for each element the log-dispersion $g_i=-\tfrac12\log\big(\max(\lVert\mathbf{f}_i-\hat{\boldsymbol{\mu}}_{m_i}\rVert^2-b_{m_i},10^{-8})/5\big)$, where $b_m$ corrects for the error in $\hat{\boldsymbol{\mu}}_m$. Quality is estimated as $\hat{q}_i=\mathrm{clip}_{[0,1]}(a\,g_i+b)$, with the two parameters fitted by least squares of $S_r/10$ on the difficulty-weighted mean of $g_i$ over the training routines (routines at the score limits 1 and 10 weighted 0.25). Because $g_i\approx-\log\sigma_0+\beta q_i$, the generating values are $a=1/\beta$ and $b=\log\sigma_0/\beta$. The naive baseline uses distances to plain-mean centroids, mapped to quality by a Gaussian kernel without routine scores. The true-link oracle uses the true centroids and the true $\sigma_0$ and $\beta$, and needs neither scores nor qualities. The quality-supervised oracle uses the true centroids and fits a monotone map from $g_i$ to the hidden qualities of the training elements. Both oracles thus use generating information unavailable to the analytic estimator; they rank elements almost identically and differ in how they place the ranking on the quality scale.

Each realisation generated 1500 routines and split them at random into 1125 training and 375 test routines; no separate calibration set was used. Recovery was measured on the test elements by Spearman's correlation between estimated and hidden quality, pooled over all test elements of a realisation, and by the mean absolute error of the element score, $D_{m_i}q_i$. Routine-score accuracy was measured by the RMSE of the rounded routine score. The main experiment used $N=60$ types, routines of 4--12 elements, $\beta=2$ and 15 independent realisations.

The synthetic experiments varied feature--quality coupling (Figure~\ref{fig:synthetic_coupling}; $\beta$ from 0 to 8, with $N=100$ types and routines of 5--12 elements, in three realisations that shared types, routines, qualities and noise across $\beta$) and in additional diagnostics, element-identity mislabelling and unequal element-type frequencies were included 
(Supplementary Figure~\ref{fig:s_robustness}). Separately, we tested the revised video pipeline under simulated errors applied to held-out routine
representations after fitting and calibration on
unperturbed data:
\begin{enumerate}
    \item Missing elements: each analysed element was removed independently with probability 0.1, 0.2 or 0.3, retaining at least one element in a routine.
    \item Noisy motion measurements: Gaussian noise had standard deviation 0.25, 0.5 or 1.0 times the corresponding training-feature standard deviation.
    \item Incorrect coarse classes: labels were replaced with probability 0.1, 0.2 or 0.3 by a different class drawn using training-class frequencies.
\end{enumerate}

Routine content was recomputed after element removal and class replacement, while the approximate tariff of a relabelled element was kept as parsed. Each condition was drawn once per test fold, giving 25 realisations per condition. The same removal and class-replacement patterns were used for score estimation and review. Motion noise was drawn separately for each review model's selected representation.
We measured changes in score error, interval coverage, review availability and selection overlap. Selection overlap was assessed among routines receiving review under both clean and perturbed conditions. These tests modified extracted representations; the broadcast videos themselves were unchanged.

\section{Results}
\label{sec:results}

\begin{figure}[!t]
\centering
\includegraphics[width=0.98\textwidth]{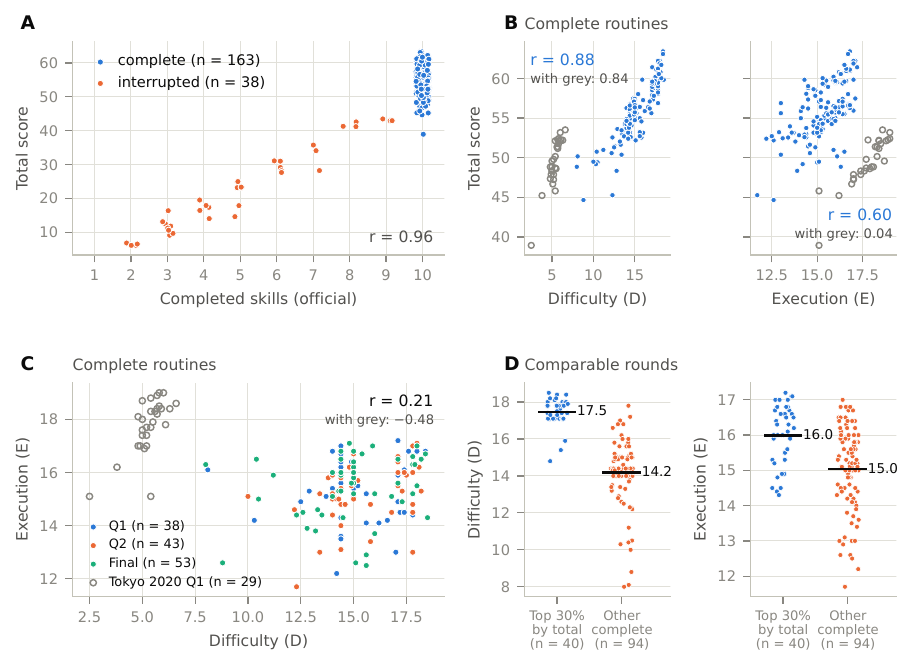}
\caption{Relationships among official routine scores.
(A) Total score against the official number of credited elements for all 201 routines.
(B) Total score against difficulty and execution for complete routines.
(C) Execution against difficulty. Hollow grey markers in (B) and (C) identify the 29 complete routines from Tokyo's first qualification round. Correlations shown in colour exclude these routines; ``with grey'' includes them. All correlations are Pearson correlations.
(D) Difficulty and execution marks for the top 30\% of complete routines by total score, and other routines. This comparison pools routines across competitions and rounds after excluding Tokyo's first qualification round. Horizontal lines indicate means.}
\vspace{-0.4cm}
\label{fig:scores}
\end{figure}

\subsection{Routine totals reflect completion and scoring conditions}
\label{sec:res_scores}

Official total scores were strongly associated with the number of credited elements (Pearson $r=0.96$; Fig.~\ref{fig:scores}A). Complete routines scored between 38.9 and 63.4 points, whereas interrupted routines scored between 6.1 and 43.5 points.
The relationship between total score and execution depended on the scoring conditions. Across all 163 complete routines, totals correlated strongly with difficulty ($r=0.84$) but weakly with execution ($r=0.04$). The 29 complete routines from Tokyo's first qualification round combined relatively low difficulty marks with high execution marks under that round's different scoring requirements. Excluding these routines increased the correlations of total score with difficulty and execution to 0.88 and 0.60, respectively (Fig.~\ref{fig:scores}B). The correlation between difficulty and execution also changed, from $-0.48$ to $0.21$ (Fig.~\ref{fig:scores}C).
Among the remaining 134 complete routines, pooled across competitions and rounds, the top 30\% by official total score comprised 40 routines. Their mean difficulty and execution marks were 17.5 and 16.0, compared with 14.2 and 15.0 for the other 94 routines (Fig.~\ref{fig:scores}D). Thus, routines with higher total scores had higher difficulty and execution marks on average, with a larger difference observed in difficulty.

\begin{figure}[!t]
\centering
\includegraphics[width=\textwidth]{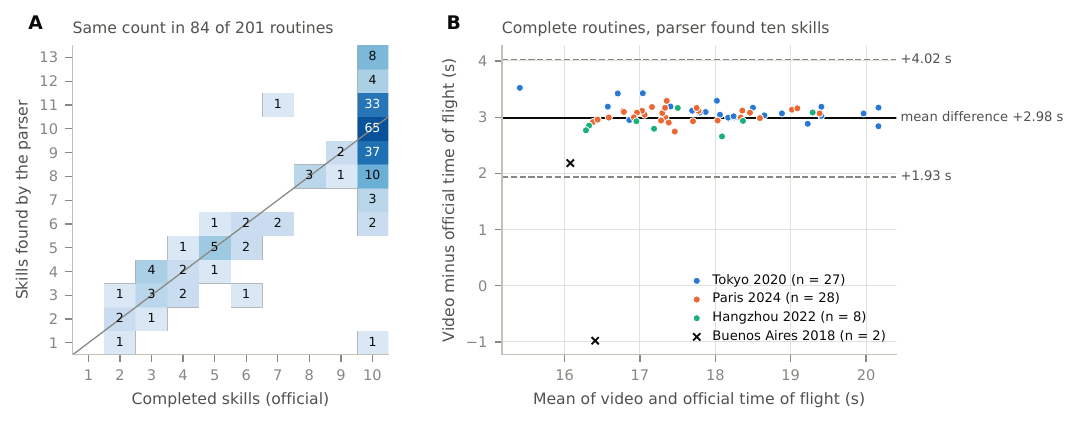}
\caption{Agreement between automatic processing and official routine measurements.
(A) Automatically parsed element counts against official counts. Cell values are numbers of routines; the diagonal indicates agreement.
(B) Bland--Altman comparison of the video-derived timing proxy and official time of flight in the 65 complete routines with ten parsed elements. The solid line indicates the mean difference and dashed lines the 95\% limits of agreement. The video proxy includes some bed-contact time.}
\vspace{-0.4cm}
\label{fig:pipeline}
\end{figure}

\subsection{Automatic element counts and motion measurements}
\label{sec:res_pipeline}

The automatic element count matched the official count in 84 of 201 routines. Most discrepancies involved one element: 47 routines were counted one short and 40 one over. Among the 163 complete routines, the parser identified exactly ten elements in 65 cases (Fig.~\ref{fig:pipeline}A). After accounting for unavailable motion descriptors, 62 complete routines contained exactly ten analysed elements.
The approximate difficulty tariff underestimated official difficulty. Among the 52 complete routines with ten parsed elements outside Tokyo's first qualification round, the mean difference was $-6.5$ points, with 95\% limits of agreement from $-9.5$ to $-3.5$ points.
The video-derived flight-time proxy overestimated official time of flight by 2.98 s on average in the 65 complete routines with ten parsed elements. Its 95\% limits of agreement were 1.93--4.02 s, outside the pre-specified tolerance of $\pm0.5$ s (Fig.~\ref{fig:pipeline}B). Inspection showed that the detected intervals included part of the contact with the trampoline bed. The proxy therefore did not provide an interchangeable measurement of official flight time.

\begin{table}[!t]
\centering
\caption{Total-score estimation on held-out athletes.
Values are mean (standard deviation) across the five repeated athlete-grouped evaluations. MAE and RMSE are in score points. Spearman's $\rho$ is calculated from the pooled test predictions within each repeat.
The upper block uses automatically parsed element counts. In the lower block, official element count and completion status are supplied, either alone or alongside the usual model inputs. These are diagnostic conditions.
For the official-count-only model, complete routines receive identical predictions within a test fold. Its pooled rank correlation is consequently sensitive to differences between fold-specific predictions.}
\label{tab:accuracy}
\small
\resizebox{0.8\textwidth}{!}{%
\begin{tabular}{lrrrr}
\toprule
 & \multicolumn{3}{c}{All routines ($n = 201$)} & Complete ($n = 163$) \\
\cmidrule(lr){2-4}\cmidrule(lr){5-5}
Model & MAE & RMSE & Spearman $\rho$ & MAE \\
\midrule
\multicolumn{5}{l}{\textit{Skill count from the video}} \\
\quad Routine content only & $4.97$ (0.09) & $7.02$ (0.13) & $0.69$ (0.01) & $4.46$ (0.11) \\
\quad Score estimate: content and motion & $4.78$ (0.19) & $7.24$ (0.26) & $0.73$ (0.01) & $4.29$ (0.14) \\
\quad With references: learned motion groups & $4.91$ (0.13) & $7.48$ (0.36) & $0.73$ (0.02) & $4.43$ (0.12) \\
\quad With references: content-adjusted totals & $4.92$ (0.12) & $7.49$ (0.35) & $0.73$ (0.02) & $4.42$ (0.12) \\
\quad With references: skill-type groups & $4.80$ (0.09) & $7.13$ (0.27) & $0.73$ (0.00) & $4.34$ (0.03) \\
\quad With random references & $4.90$ (0.14) & $7.38$ (0.31) & $0.73$ (0.02) & $4.41$ (0.13) \\
\quad With one shared reference library & $4.91$ (0.17) & $7.47$ (0.42) & $0.73$ (0.02) & $4.42$ (0.12) \\
\addlinespace
\multicolumn{5}{l}{\textit{Official skill count given}} \\
\quad Official skill count alone & $3.11$ (0.03) & $4.01$ (0.04) & $0.37$ (0.04) & $3.40$ (0.04) \\
\quad Routine content & $2.01$ (0.03) & $2.73$ (0.04) & $0.87$ (0.01) & $2.06$ (0.04) \\
\quad Score estimate: content and motion & $1.93$ (0.08) & $2.87$ (0.62) & $0.90$ (0.01) & $1.95$ (0.12) \\
\quad With references: learned motion groups & $1.97$ (0.07) & $2.79$ (0.34) & $0.89$ (0.01) & $2.00$ (0.11) \\
\quad With references: skill-type groups & $2.01$ (0.06) & $2.69$ (0.08) & $0.89$ (0.01) & $2.03$ (0.09) \\
\bottomrule
\end{tabular}

}
\end{table}

\subsection{Total-score estimation on held-out athletes}
\label{sec:res_accuracy}

Table~\ref{tab:accuracy} reports the athlete-grouped evaluation. The content-only model achieved an MAE of 4.97 points. Adding motion yielded an MAE of 4.78 points and increased Spearman's $\rho$ from 0.69 to 0.73, while RMSE increased from 7.02 to 7.24 points. The paired MAE difference was $-0.20$ points (95\% confidence interval [CI]: $-0.45$ to $0.06$), so an improvement over routine content alone was not established.
Published results on Trampoline-AQA are not included as direct benchmarks because they used a different evaluation protocol (Section~\ref{sec:disc_supervision}).

The reference comparisons did not demonstrate a scoring advantage. The learned-group reference model achieved an MAE of 4.91 points, compared with 4.92 for content-adjusted references, 4.90 for random references and 4.91 for a pooled memory. Grouping references by coarse element class yielded an MAE of 4.80 points. The learned-group reference model had an MAE 0.13 points higher than the reference-free estimator (95\% CI: 0.03 to 0.24; Holm-adjusted $p=0.04$). This difference was smaller than the 0.25-point interpretive reference margin. The choice of the reference-free model as the framework's score estimator followed these comparisons.

Providing official element count and completion status substantially reduced prediction error. These variables alone achieved an MAE of 3.11 points. When added to the usual inputs, the content-only and content-plus-motion models achieved MAEs of 2.01 and 1.93 points, respectively. Their paired difference remained uncertain (95\% CI: $-0.23$ to $0.09$). These diagnostic conditions used information unavailable to the main video-based system.
A severe parsing failure produced an implausible score estimate: one complete routine was represented by a single parsed element, and the unconstrained motion-based estimator predicted a mean total of $-6.3$ points across repeats. This routine was retained in the reported results.

\subsection{Motion and routine-level execution scores}
\label{sec:res_execution}

The motion contribution to the total-score prediction retained a modest association with routine execution. After adjustment for the content-only prediction, difficulty, and the indicator for Tokyo's first qualification round, the mean within-fold partial Spearman correlation was 0.23 (95\% CI: 0.11 to 0.33).
When each routine's predictions were averaged across the five repeats, the partial correlation was 0.30 (95\% CI: 0.15 to 0.44), adjusting for the content-only prediction, difficulty, competition, and round. These estimates differ in both prediction aggregation and scoring-context adjustment; their difference cannot be attributed to averaging alone.
Direct execution-score prediction showed little improvement over routine content. The execution-supervised model with coarse-class references achieved an MAE of 1.67 execution points, compared with 1.69 for the content-only model. The paired difference had a 95\% CI of $-0.12$ to $0.09$. Thus, the association with execution did not translate into a clear improvement in execution-score prediction.

\subsection{Gold-exemplar selection changes the comparisons but does not validate local errors}
\label{sec:res_review}

\begin{table}[t]
\centering
\caption{Gold-reference selection and element-review diagnostics on held-out athletes.
Columns indicate the training target, reference-selection rule and number of models. ``Best E'' uses high-execution training routines selected within competition and round. Score percentiles refer to complete training routines.
Correlations relate summed deviations to execution marks, adjusting for difficulty unless otherwise indicated. ``Within-fold'' averages correlations across 25 test folds; ``averaged over retrainings'' uses routine outputs averaged across five repeats. Intervals are 95\% athlete-bootstrap confidence intervals.
Selection overlap is the mean pairwise Jaccard index across repeats. Chance-adjusted diagnostics account for the number of analysed elements and include routines with at least four analysed elements.
$^{a}$High execution percentiles reflect the reference-selection rule, not verified exemplar quality.
$^{b}$Primary review analysis: selected elements in review-eligible routines, adjusting for difficulty and round.}
\label{tab:review}
\small
\resizebox{0.9\textwidth}{!}{%
\providecommand{\cicell}[2]{\begin{tabular}[c]{@{}c@{}}#1\\[-1pt]{\scriptsize #2}\end{tabular}}
\begin{tabular}{lccccc}
\toprule
Trained on & Totals & E & E & E & E \\
References from & top totals & top totals & random & best E & best E \\
Models combined & 1 & 1 & 1 & 1 & 5 (element-review ensemble) \\
\midrule
\multicolumn{6}{l}{\textit{Where the references come from}} \\
\quad Same competition & 0.35 & 0.38 & 0.43 & 0.45 & 0.44 \\
\quad D percentile, median & 0.76 & 0.77 & 0.38 & 0.55 & 0.55 \\
\quad E percentile, median & 0.56 & 0.57 & 0.42 & 0.71$^{a}$ & 0.71$^{a}$ \\
\addlinespace
\multicolumn{6}{l}{\textit{Correlation of deviations with E at fixed D}} \\
\quad Within-fold estimate & \cicell{$0.07$}{[$-0.05$, $0.18$]} & \cicell{$0.11$}{[$-0.01$, $0.23$]} & \cicell{$0.11$}{[$-0.02$, $0.23$]} & \cicell{$-0.02$}{[$-0.13$, $0.12$]} & \cicell{$-0.04$}{[$-0.16$, $0.11$]} \\
\quad Averaged over retrainings & \cicell{$0.05$}{[$-0.12$, $0.23$]} & \cicell{$0.26$}{[$0.07$, $0.42$]} & \cicell{$0.22$}{[$0.04$, $0.39$]} & \cicell{$0.07$}{[$-0.12$, $0.25$]} & \cicell{$-0.07$}{[$-0.24$, $0.13$]} \\
\quad selected elements only$^{b}$ & --- & --- & --- & --- & \cicell{$-0.12$}{[$-0.30$, $0.10$]} \\
\addlinespace
\multicolumn{6}{l}{\textit{Selection overlap across retrainings}} \\
\quad Jaccard index (chance 0.24) & 0.40 & 0.46 & 0.44 & 0.46 & 0.59 \\
\addlinespace
\multicolumn{6}{l}{\textit{Last element selected}} \\
\quad Interrupted routines & 0.81 & 0.74 & 0.78 & 0.80 & 0.88 \\
\quad Complete routines & 0.30 & 0.28 & 0.30 & 0.29 & 0.27 \\
\quad Difference beyond chance & \cicell{$0.27$}{[$0.17$, $0.38$]} & \cicell{$0.23$}{[$0.11$, $0.35$]} & \cicell{$0.26$}{[$0.12$, $0.38$]} & \cicell{$0.28$}{[$0.16$, $0.39$]} & \cicell{$0.37$}{[$0.26$, $0.48$]} \\
\bottomrule
\end{tabular}

}
\end{table}

\begin{figure}[!t]
\centering
\includegraphics[width=1\textwidth]{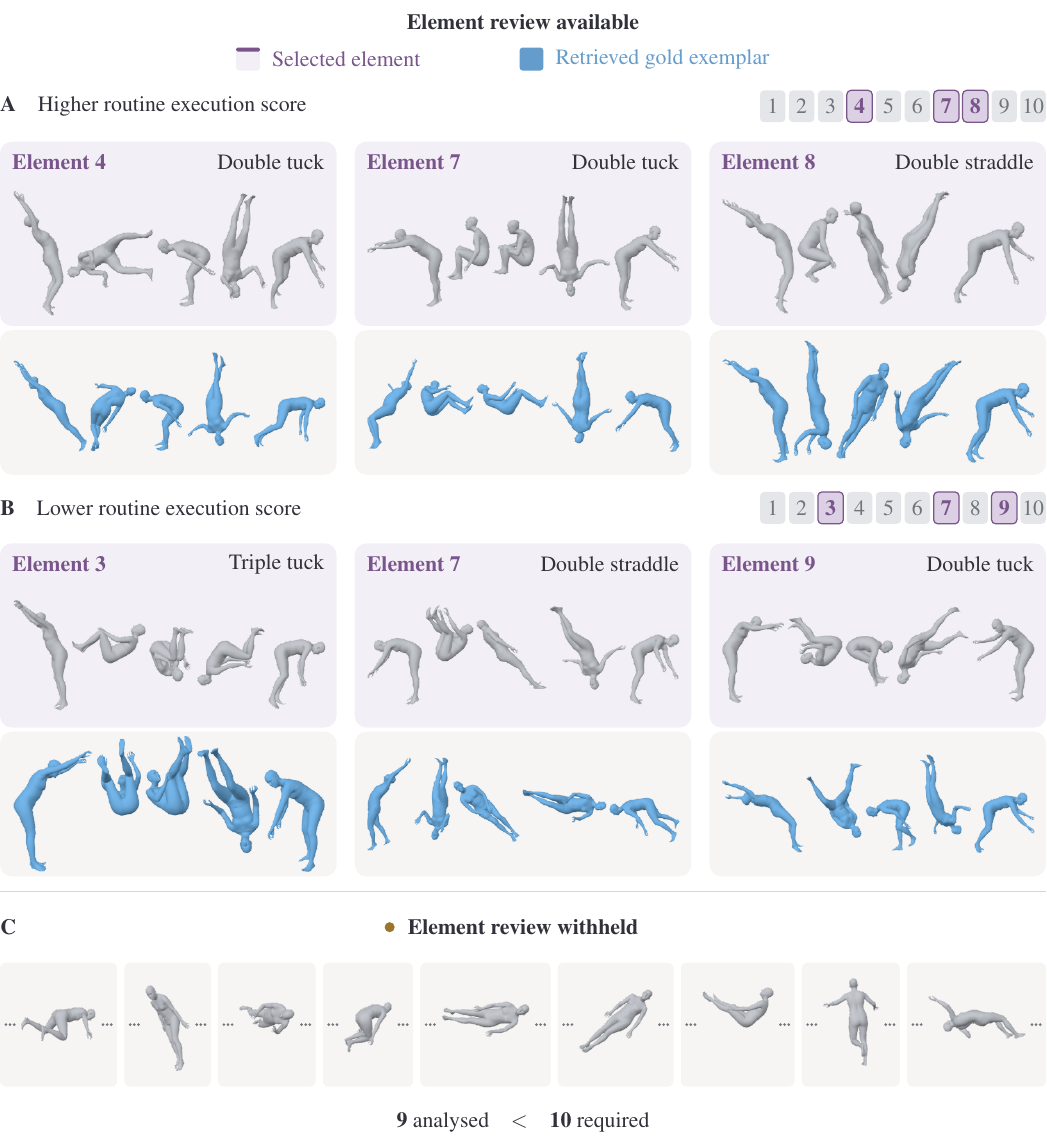}
\vspace{-0.3cm}
\caption{\textbf{GoldToken element review.} (A,B) Selected movements (grey) are paired with retrieved examples from high-execution routines (blue). Higher and lower scores refer to the whole routine. (C) Review is withheld because only nine elements could be analysed; ten are required. Each tile shows one pose from a movement, with dots indicating other frames.}
\vspace{-0.2cm}
\label{fig:examples}
\end{figure}

Reference selection changed the characteristics of the retrieved examples (Table~\ref{tab:review}). With total-score supervision and references selected by totals, the reference routines had median difficulty and execution percentiles of 0.76 and 0.56. For the final element-review ensemble, using references selected by execution within competition and round, these percentiles were 0.55 and 0.71. The higher execution percentile follows from the selection rule.
Learned motion groups showed little agreement with the automatic coarse element classes: normalised mutual information was 0.015, and 24\% of retrieved references shared the query element's coarse class. The coarse-class memory enforced class matching except when a pooled-memory fallback was required, which occurred for approximately 1\% of the final element-review ensemble's references.
The primary review analysis included 62 complete routines receiving review. After adjustment for difficulty and round, the summed deviations of the three selected elements had a partial Spearman correlation of $-0.12$ with routine execution (95\% CI: $-0.30$ to $0.10$). The interval included zero and remained compatible with a moderate negative association; the analysis did not establish a relationship between selected deviations and execution marks.
Combining five models increased selection consistency. Across the 186 routines with at least four analysed elements, the mean Jaccard overlap of the three selected elements across retraining repeats was 0.59, compared with 0.46 for a single execution-supervised model and a chance baseline of 0.24. The chance baseline accounts for the number of analysed elements in each routine, and these comparisons include routines for which element review was withheld.

\begin{figure*}[!t]
    \centering
    \includegraphics[width=0.98\linewidth]{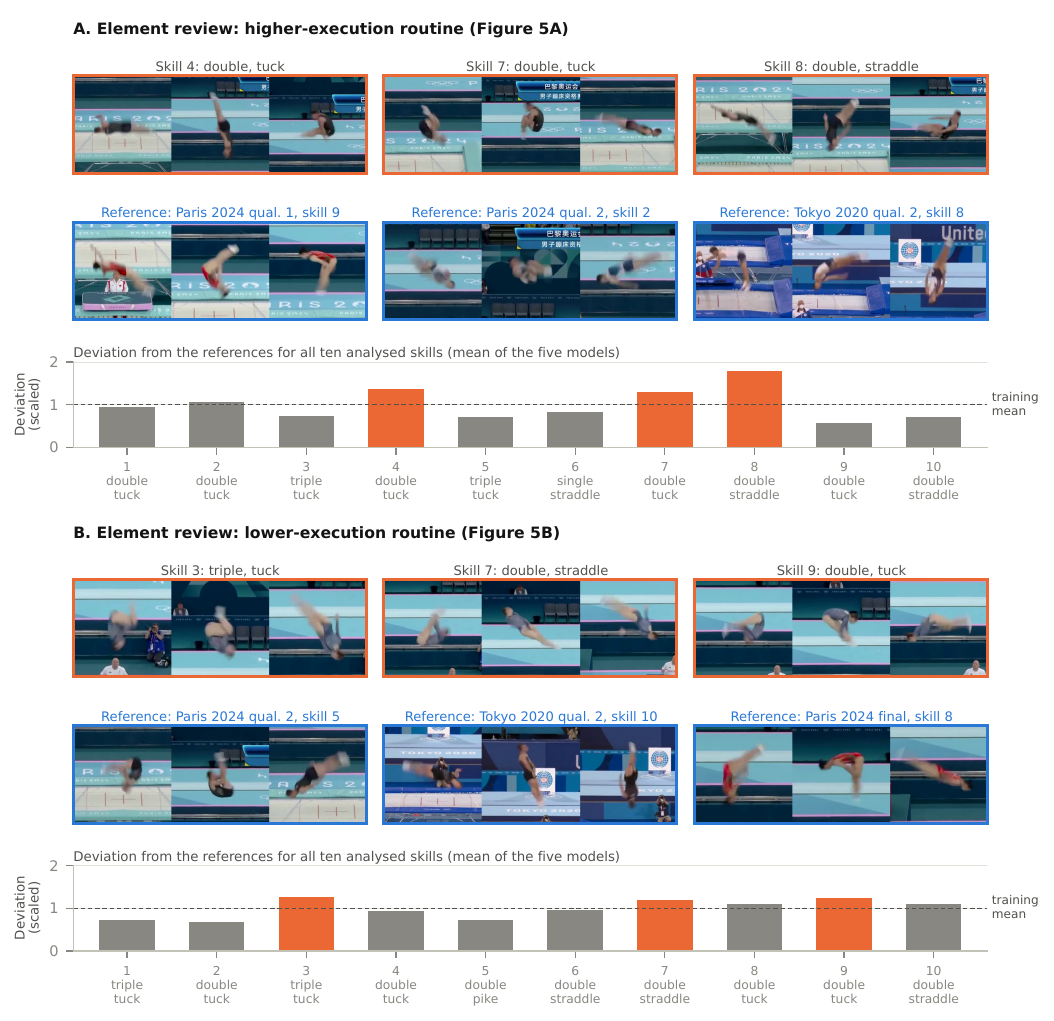}
    \caption{Source-video examples of element review for the two routines shown in Figure~\ref{fig:examples}A,B.
    (A) A routine with a higher execution mark.
    (B) A routine with a lower execution mark.
    For each of the three selected elements, orange frames show representative broadcast images from early flight, near the flight apex, and late flight. Blue frames show the corresponding images from the highest-ranked retrieved gold exemplar, drawn from a training routine. Reference labels identify the competition, round and element number of each exemplar. Exemplars were selected using the consensus ranking of the five-model review branch.
    The lower plots show the normalised deviation magnitude for each of the ten analysed elements, averaged across the five models. The dashed line at one represents the mean deviation over the training elements. Orange bars indicate the three elements selected for review, while grey bars represent the remaining elements. Element classes are automatically estimated and are not verified FIG skill identities. These examples illustrate the retrieved comparisons without establishing that the selected elements contain execution errors.}
    \label{fig:video_examples}
    \vspace{-0.3cm}
\end{figure*}

In the positional diagnostic, using the same 186 routines, the last analysed element was selected in 88\% of the 24 interrupted routines and 27\% of the 162 complete routines, averaged across the five repeats. After adjusting for the expected chance selection probability of $3/n$ for each routine, where $n$ is its number of analysed elements, the difference between interrupted and complete routines was 0.37 (95\% CI: 0.26 to 0.48). Most interrupted routines were ineligible for displayed review, so this result describes the underlying rankings rather than the review outputs shown to users.
Fig.~\ref{fig:examples} illustrates two routines receiving review and one complete routine with only nine usable element descriptors, for which review was withheld. The reconstructed motion shows the selected elements alongside their retrieved comparisons. These examples illustrate the system outputs without establishing that the selected elements contain execution faults.
Fig.~\ref{fig:video_examples} provides the corresponding source-video views and deviation profiles for the two review-eligible cases. Together, these views make the model outputs inspectable; they do not provide expert confirmation of execution errors.

\begin{figure}[!t]
\centering
\includegraphics[width=0.97\textwidth]{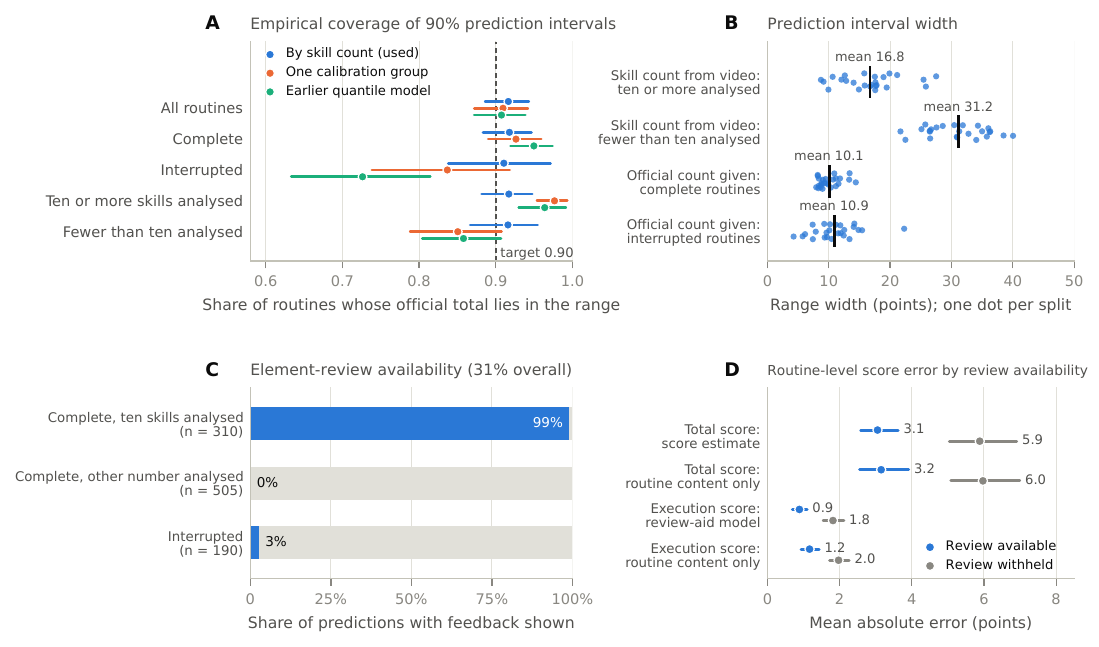}
\caption{Score uncertainty and availability of element review.
(A) Empirical coverage of nominal 90\% intervals. Blue denotes calibration stratified by analysed element count, orange denotes pooled calibration and green denotes the quantile-based comparator. Error bars are 95\% athlete-bootstrap confidence intervals.
(B) Interval widths across the 25 test folds, including the official-count diagnostic.
(C) Review availability; counts refer to test predictions, with five predictions per routine.
(D) Score errors for predictions with review available or withheld, including content-only controls. These conditional errors describe the selected subsets; they are not element-level validation measures.}
\vspace{-0.5cm}
\label{fig:confidence}
\end{figure}

\subsection{Score uncertainty and availability of element review}
\label{sec:res_confidence}

The nominal 90\% prediction intervals contained the official total for 92\% of test predictions (95\% CI: 89\% to 94\%; Fig.~\ref{fig:confidence}A). Coverage across individual test folds ranged from 80\% to 100\% and was below 85\% in seven of the 25 folds.
Mean interval width was 24.4 score points: 16.8 points for routines with at least ten analysed elements, and 31.2 points for those with fewer than ten. Supplying the official element count reduced the mean width to 10.2 points while retaining 92\% coverage (Fig.~\ref{fig:confidence}B).
The calibrated training-group mean baseline also achieved 92\% coverage. For routines with at least ten analysed elements, its interval width was 14.6 points, compared with 16.8 for the model. Adding motion did not clearly narrow intervals relative to routine content alone: the width difference was 0.20 points (95\% CI: $-0.13$ to $0.51$). The interval experiment had an MAE of 5.00 points, compared with 4.78 in the main point-prediction evaluation, because part of the training data was reserved for calibration.
Element review was available for 31\% of the 1005 test predictions, comprising five predictions per routine (Fig.~\ref{fig:confidence}C). It was available for 99\% of predictions from complete routines with exactly ten analysed elements and for none from complete routines with another analysed count. One interrupted routine was incorrectly represented by ten analysed elements and also received review.
Total-score MAE was 3.05 points when review was available and 5.88 when it was withheld. The content-only baseline showed a similar separation, at 3.15 and 5.97 points. Execution-score MAE was also lower when review was available, at 0.9 versus 1.8 points for the execution-supervised model and 1.2 versus 2.0 points for the content-only baseline (Fig.~\ref{fig:confidence}D). These lower errors therefore characterised the selected subset and did not establish the correctness of the element-review outputs.

\subsection{Element-quality recovery in the synthetic study}
\label{sec:res_synthetic}

\begin{figure}[t]
\centering
\includegraphics[width=0.95\textwidth]{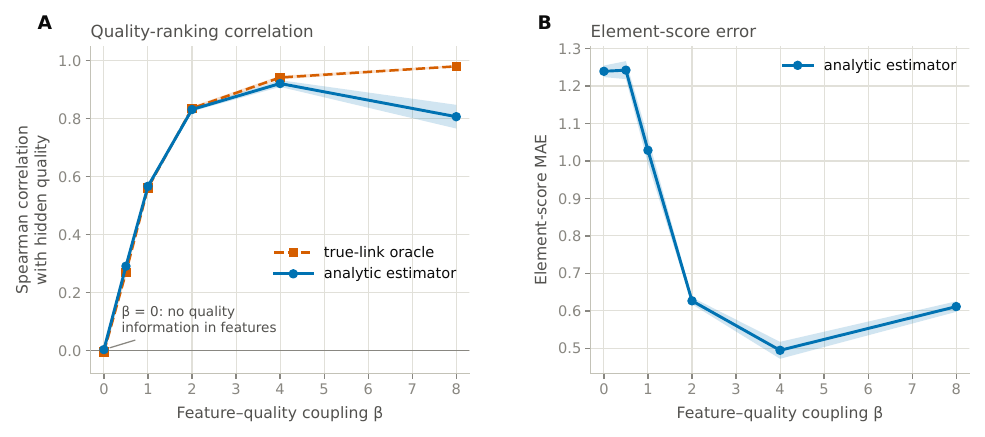}
\caption{Controlled synthetic diagnostic of feature--quality coupling. The parameter $\beta$ controls how strongly the generated measurement depends on hidden element quality (Equation~\ref{eq:synthetic_generator}).
(A) Rank correlation with hidden quality for the analytic estimator and the true-link oracle, which knows the true centroids and link.
(B) Element-score mean absolute error for the analytic estimator.
Each point is the mean of three realisations of 1500 routines with 100 element types, which share types, routines, qualities and noise across $\beta$; shaded bands show $\pm$1 standard deviation across the three realisations.
The analytic estimator improves over intermediate coupling values but loses accuracy at the strongest tested setting. These results concern a simplified synthetic estimator and do not measure the accuracy of element review on competition videos.}
\label{fig:synthetic_coupling}
\end{figure}

In the synthetic attribution experiment, using 15 realisations of 1500 generated routines, the analytic estimator achieved a Spearman correlation of 0.834 with hidden element quality, compared with 0.833 for the baseline that did not use routine scores, and 0.837 for the true-link oracle. These pooled correlations partly reflected differences between performer classes. Within the high-, medium- and low-performing classes, the analytic estimator's correlations were 0.35, 0.78 and 0.54, respectively.
The analytic estimator achieved a routine-score RMSE of 0.85 on the synthetic 1--10 scale, compared with 0.86 for the no-score baseline. Thus, although local quality could be ranked under the generating assumptions, the results did not establish an additional ranking advantage from routine-score supervision.
The feature--quality coupling experiment further examined the conditions supporting recovery (Fig.~\ref{fig:synthetic_coupling}). When generated features contained no information about quality ($\beta=0$), the recovered rankings were close to chance. Ranking performance improved as coupling increased to intermediate values, but deteriorated at the strongest tested setting: the analytic estimator's correlation decreased from 0.92 at $\beta=4$ to 0.81 at $\beta=8$, while the true-link oracle's correlation increased from 0.94 to 0.98. The analytic estimator's element-score MAE also increased from 0.49 to 0.61 across these settings.
Additional diagnostics examined element-identity mislabelling and unequal element-type frequencies (Supplementary Fig.~\ref{fig:s_robustness}). Test-time identity errors caused greater deterioration than training-time errors, while recovery for rare element types declined as their frequency decreased. These experiments concern the specified synthetic generator and do not validate local execution-error detection in competition videos.

\subsection{Sensitivity to simulated processing errors}
\label{sec:res_errors}

The processing-error tests used the estimator fitted for the interval experiment, with a clean-input MAE of 5.00 points. Missing elements caused the largest deterioration. At an element-removal probability of 0.30, MAE increased to 13.3 points and interval coverage decreased from 92\% to 62\%. Element review was withheld for 97\% of predictions.
Motion noise had a smaller effect on total-score error: MAE reached 5.5 points at the largest tested noise level, equal to one training-feature standard deviation. However, noise equal to one-quarter of a training-feature standard deviation changed the selected element set in 34\% of routines receiving review under both clean and noisy inputs. Review availability changed little at this noise level.
With a coarse-class replacement probability of 0.10, score MAE was 5.1 points and 77\% of selected sets remained unchanged. Thus, small changes in routine-score error could accompany changes in the elements presented for examination.
Under element removal, selection overlap was evaluated only for routines receiving review before and after perturbation. These routines retained all ten analysed elements required by the review rule, so unchanged selections arose by construction. This conditional result does not demonstrate robustness to missing elements. Full severity curves are provided in Supplementary Fig.~\ref{fig:s_errors}.
\section{Discussion}
\label{sec:discussion}

GoldToken recovered a modest routine-level signal associated with execution, while its element-review outputs remained harder to interpret. References did not provide a clear scoring advantage, and the measured association between selected deviations and routine execution was uncertain. Element-level fault accuracy could not be measured because deduction labels were unavailable. These findings distinguish the information available from routine scores from the evidence needed to interpret individual movement comparisons.

\subsection{What routine-level supervision can recover}
\label{sec:disc_supervision}

Routine completion and content were strong predictors of total score. Providing official element counts substantially reduced prediction error, whereas adding motion to automatically estimated content did not produce a clear improvement (Table~\ref{tab:accuracy}). This makes element recognition a central measurement issue for the application. Errors in counts, classes, and timing affect the information entering both branches before score learning or reference comparison takes place (Fig.~\ref{fig:overview}).
Scoring context also changes what a high total represents. The relationship between total and execution differed when routines with different difficulty requirements were pooled (Fig.~\ref{fig:scores}). Execution-based reference selection within competition and round addresses this difference more directly than selection by total score. It does not, however, isolate execution quality from all variations in routine composition. The adjusted association between motion and execution indicates some information beyond the measured content variables, but the uncertain improvement in direct execution-score prediction limits its practical interpretation.
CoRe~\cite{yu2021core} and FineDiving~\cite{xu2022finediving} provide established approaches to reference-based AQA. More recently, FineGrade~\cite{li2026finegrade} introduced FineGym-AQA, combining fine-grained gymnastics action annotations with verified official difficulty, execution, neutral-deduction and total scores. Although this provides richer supervision aligned with judging rules, the score components are recorded at the event level rather than as execution deductions for individual elements. Our comparisons examine reference mechanisms within a shared representation and selection protocol rather than reproducing these published systems. The absence of a scoring advantage here therefore concerns this pipeline and dataset, and does not establish that reference-based approaches are generally ineffective for AQA.
The original Trampoline-AQA study~\cite{lin2025trampoline} reported a Spearman rank correlation of 0.938 for total-score estimation, compared with 0.73 for our content-plus-motion model. However, that study used a fixed split of 155 training and 51 test videos, whereas our evaluation used repeated athlete-grouped cross-validation on 201 routines with automatically parsed elements. The architectures and input representations also differ. These results are therefore not directly comparable, and our experiments do not establish competitive score-estimation performance relative to published AQA methods.

\subsection{What gold-exemplar retrieval can support}
\label{sec:disc_retrieval}

Gold-exemplar retrieval produces a candidate movement paired with a reference that can be inspected (Fig.~\ref{fig:examples}). Its potential role in performance analysis is to organise comparisons for examination. Selecting references from high-execution routines defines their provenance, but a strong routine mark does not certify every element within that routine.
Coarse-class matching makes the selection rule explicit, although the classes omit twist count and rotation direction and are themselves automatically estimated. Large deviations may consequently reflect differences between movements that are not technically equivalent. Their unsigned magnitude also gives no direction for a correction and cannot be read as a deduction in score points.
The primary review association was imprecise and remained compatible with a moderate negative relationship (Table~\ref{tab:review}). This leaves uncertainty about the execution information in the deviations, while the absence of local labels prevents assessment of whether the selected elements incurred deductions. Combining models made selections more repeatable, but repeatability and fault accuracy are different properties.
Video modelling and feedback have supported skill learning in gymnastics and trampoline studies~\cite{boyer2009,stemarie2011}. These findings motivate visual comparisons, but the effects of GoldToken's automatic selections on coaching decisions, review time or athlete learning were not measured.

\subsection{What the controlled diagnostics add}
\label{sec:disc_diagnostics}

The synthetic study illustrates conditions under which hidden element quality can be recovered from features generated with a known relationship to quality. However, the similar ranking performance of the analytic estimator and the no-score baseline indicates that recovery cannot be attributed to routine-score supervision alone. Moreover, the pooled correlations do not establish accurate quality ranking within individual routines.
At the strongest feature--quality coupling, the analytic estimator deteriorated while the oracle's ranking improved, exposing a limitation of the estimator even in that simplified setting (Fig.~\ref{fig:synthetic_coupling}). The experiment clarifies conditions under which recovery can occur; it does not validate the connection between reconstructed video features and real execution faults.
The video-pipeline perturbations identify a different limitation. Missing elements strongly affected score estimates and interval coverage, while motion noise could change element selections with relatively little change in score error. Routine-score accuracy is therefore insufficient to assess the stability of review outputs. Measurement quality, score accuracy and selection stability need separate evaluation. These tests reveal sensitivity to controlled changes in extracted representations, rather than covering every possible broadcast-video or reconstruction failure.

\subsection{Practical interpretation and limitations}
\label{sec:disc_limitations}

The current score errors and broad prediction intervals limit use for distinguishing closely ranked performances. Coverage near the nominal level does not imply precise prediction for an individual routine, and the intervals provide no probability that a selected element contains a fault (Fig.~\ref{fig:confidence}). Review was available for only 31\% of test predictions. Lower score errors in this subset also occurred for the content-only baseline, consistent with selection of easier cases rather than evidence of accurate local feedback. Motion noise could alter selections without triggering withholding, so passing the review rule should not be interpreted as a guarantee of reliability.
The primary review analysis involved only 62 complete routines, limiting precision. Body proportions, individual style, viewpoint and reconstruction errors remain possible contributors to deviations. Each token summarises an entire element, which can obscure brief faults or their timing; the current outputs do not locate a fault within an element. The analysis also excludes routines for which parsing failed completely.
Athlete-grouped evaluation tests athletes excluded from model fitting within the competition environments represented in the dataset. It does not establish transfer to other venues, camera setups, training settings or sports. The parser and coarse classes are specific to trampoline.
Pipeline development and selection of the score estimator were informed by analyses of the same dataset. Restricting fitted transformations to training data within each split does not remove the influence of these development choices. Comparators also shared settings selected for the full reference model, limiting conclusions about independently optimised alternatives. An independent dataset was not used to evaluate the final system after these development decisions.
\section{Conclusion}
\label{sec:conclusion}

We presented GoldToken, a framework for routine-level assessment and gold-exemplar retrieval in trampoline gymnastics. It separates total-score estimation from an element-review branch trained on routine execution scores. Routine completion and automatic element recognition strongly influenced score estimation. Motion retained a modest association with routine execution, but reference comparisons provided no clear scoring advantage. Combining review models improved selection consistency, while selected deviations showed no clear association with routine execution. 
The synthetic study showed that hidden element quality could be ranked under an assumed relationship between features and quality, but routine-score supervision provided no clear ranking advantage over a baseline that did not use those scores.
These results do not establish that the available routine-level scores can identify local execution faults in competition videos.
GoldToken provides candidate movements and reference comparisons for inspection. Without element-level deduction labels, fault-localisation accuracy remains unknown, and benefits for coaching have not been demonstrated.

\backmatter


\bibliography{main}

\ifGoldTokenIncludeSupplement
  \clearpage
  \pdfbookmark[0]{Supplementary Material}{goldtoken-supplement-start}
\clearpage

\setcounter{section}{0}
\setcounter{table}{0}
\setcounter{figure}{0}
\setcounter{equation}{0}

\renewcommand{\thesection}{S\arabic{section}}
\renewcommand{\thesubsection}{\thesection.\arabic{subsection}}
\renewcommand{\thetable}{S\arabic{table}}
\renewcommand{\thefigure}{S\arabic{figure}}
\renewcommand{\theequation}{S\arabic{equation}}

\renewcommand{\theHsection}{supp.\arabic{section}}
\renewcommand{\theHtable}{supp.\arabic{table}}
\renewcommand{\theHfigure}{supp.\arabic{figure}}
\renewcommand{\theHequation}{supp.\arabic{equation}}


\section*{Supplementary Material}

\section{Evaluation and fitting protocol}
\label{sec:s_evaluation}

\subsection{Fitting and calibration boundaries}

Table~\ref{tab:s_fitting} summarises the data partitions used at different stages of GoldToken. The evaluation protocol is described in Section~2.6 of the main manuscript. Model fitting and reference construction used the relevant training partitions, while the outer test athletes were excluded from model fitting.

\textit{Splits and seeds.} The outer splits used scikit-learn's stratified group $k$-fold (five folds, shuffled, grouped by athlete and stratified by official completion), with random seeds 0 to 4 for repeats 0 to 4; a split is identified as repeat $r$, fold $f$. Each outer fold has a base seed $s=1000r+f$. The inner three-fold athlete-grouped split used for selection takes seed $s$. In the interval experiment, the calibration athletes are one fold of a three-fold athlete-grouped split with seed $s+77$ (on average 109 proper-training and 52 calibration routines per fold). The five training subsets of the review ensemble come from a five-fold athlete-grouped split with seed $s+91$, and member $k$ uses seed $s+100(k+1)$ for its own selection and fitting. Principal components, $k$-means and the out-of-fold content predictions use fixed seeds. 
Athlete identities were disjoint between the outer training and test partitions, and between the proper-training and calibration partitions
in the prediction-interval experiment.

\begin{table}[!b]
\centering
\caption{Data used by fitted stages of the revised pipeline. Inner training data are used during model selection; outer training data are used for the corresponding final fit. Calibration and ensemble subsets are specified separately.}
\label{tab:s_fitting}
\small
\resizebox{0.9\textwidth}{!}{%
\begin{tabular}{
>{\raggedright\arraybackslash}p{0.26\textwidth}
>{\raggedright\arraybackslash}p{0.80\textwidth}}
\toprule
Stage & Data and supervision \\
\midrule
Routine-content extraction &
Automatic element counts, coarse classes and approximate tariff; competition, round and sex are included as context. No fitting; the parser's fixed rules use no scores. \\
Candidate representations &
Pool of 36 representations developed during
exploratory analyses of the same dataset;
all learned preprocessing transformations
refitted within the corresponding training partition. \\
Feature standardisation and class centring &
Elements from the fitting routines only. \\
Score-supervised projection &
Elements from the fitting routines and their routine targets: totals for score estimation,
execution marks for the review branch. \\
Representation and model-setting selection &
Inner athlete-grouped validation within the outer training set. \\
Learned motion groups &
Fitting elements only; used in the learned-group comparators. \\
Reference selection and memory construction &
Fitting routines only. The final review branch uses execution marks ranked within competition and round. \\
Ridge readout &
Fitting routines and the appropriate routine-level target; penalty selected within these data (13 values from $10^{-2}$ to $10^{4}$, leave-one-out, not grouped by athlete). \\
Five-model review ensemble &
Each model uses four-fifths of the outer-training athletes. \\
Novelty threshold &
For each ensemble model, the remaining fifth of
outer-training athletes, excluded from that
model's fit. \\

Prediction-interval calibration &
Absolute prediction errors on calibration athletes,
separate from the proper-training athletes used
to fit the interval estimator and to select its representation, settings and penalties. \\
\bottomrule
\end{tabular}}
\end{table}

\textit{Fitting sequence.} Within each outer fold: (i) the candidate representations are rebuilt with standardisation, per-skill adjustment and principal components fitted on the fitting elements; (ii) each candidate is scored by inner validation with six motion groups, a 30\% reference fraction and five projection dimensions; (iii) the best candidate is scored over the 27 combinations of groups, reference fraction and dimension; (iv) the selected configuration is refitted on all fitting routines, with the ridge penalty chosen by leave-one-out on the same routines; (v) only then are the test routines predicted. In the interval experiment, steps (i)--(iv) run on the proper-training athletes alone, so the calibration athletes influence neither the representation nor any setting or penalty; their absolute errors set the interval width. Each member of the review ensemble runs steps (i)--(iv) on its own subset, and its novelty threshold comes from the outer-training athletes left out of that subset.

\subsection{Analysis provenance}
\label{sec:s_provenance}

The GoldToken pipeline was developed through exploratory analyses of the Trampoline-AQA dataset. The pool of 36 candidate motion representations was assembled during earlier analyses of these videos, including comparisons informed by routine-level execution scores. Although
representation selection was subsequently performed within each training partition, the candidate pool was not independent of the dataset used for evaluation.

The final processing configuration and model choices were also informed by earlier analyses. These included the selection of a reference-free total-score estimator, the use of a five-model ensemble for element review, and revisions to element classification and reference selection.
An earlier implementation fitted some unsupervised transformations using the complete dataset. The analyses reported in this manuscript were subsequently repeated with all learned transformations fitted within the corresponding training partitions.

The reported athlete-grouped evaluation therefore assesses performance on athletes excluded from model fitting, but it does not provide independent confirmation of the final configuration after these development decisions. No separate, untouched dataset was available for this purpose.

The videos came from four competitions, each represented by a single broadcast view. Because the evaluation splits were grouped by athlete rather than competition or video source, the results do not establish generalisation to unseen competition
environments or camera configurations.

\section{Technical implementation}
\label{sec:s_implementation}

The main manuscript describes the GoldToken processing pipeline, supervised element-token projection, routine-score estimator, gold-exemplar retrieval, and review-availability criteria. This section records additional implementation considerations for reproducing the experiments.

\subsection{Feature computation and numerical settings}
\label{sec:s_features}

The candidate motion representations differed in their feature families, dimensionality, and optional adjustment for the parsed skill. Every representation subsequently used coarse-class centring before the supervised projection. All learned transformations were fitted within the corresponding training partition.
Routine-content descriptors used every automatically parsed element, whereas motion-based summaries used only elements with valid descriptors.

\textit{Parser.} Bed contacts are local maxima of the vertical centre of the athlete's box (12 frames per second, Savitzky--Golay smoothing with window 5 and order 2), at least eight frames apart and with a prominence of at least 0.12 times the range between the 5th and 95th percentiles of that signal. A flight between two contacts is an element when its net somersault rotation, the dominant unwrapped Euler angle of the 12-frame-per-second global orientation, is at least 0.45 turns. The opening phase starts at the latest flight frame with a hip or knee angle below 135$^{\circ}$. For counting, PromptHMR was re-run on all frames at 25 frames per second, with the athlete box interpolated by time. The global orientation was smoothed by a forward and backward geodesic exponential filter on the rotation group (weight 0.3). Somersaults are the winding number of the body's long axis $\mathbf{L}(t)$ in the plane with normal $\sum_t\mathbf{L}(t)\times\mathbf{L}(t+1)$, and twists the accumulated rotation about the long axis from a swing--twist decomposition of each frame-to-frame rotation. Quarter somersaults and half twists are $\mathrm{round}(4|\cdot|)$ and $\mathrm{round}(2|\cdot|)$. Body position uses interior hip (neck--hip--knee) and knee (hip--knee--ankle) angles, the smaller of the two sides, and the angle between the thighs, at the flight frame with the smallest sum of hip and knee angles. Elements whose flight phase contains no frame receive no motion descriptor (67 elements); routines are excluded only when no element is parsed (five routines).


\textit{Candidate representations.} The 36 candidates are built from seven sources, each computed per element.
(1)~Engineered kinematics (173 measurements): the somersault and twist curves over a 21-frame window centred on the top of the flight; the minimum hip and knee angles and the thigh angle over the window; the body-centre position over the window; and five scalars (flight time, height, horizontal travel, distance from the routine's centre and opening time).
(2)~The same plus the window-mean body pose (311 measurements).
(3)~Source (2), standardised and reduced to 64 principal components, whose scores were standardised again before the optional skill adjustment and final PCA. Without the skill adjustment, this second standardisation gives the components approximately equal variance, leaving no preferred directions for the final PCA.
(4)~Body orientation (267 measurements): the global orientation relative to the top of the flight over the 21-frame window plus the window-mean pose and body-centre position.
(5)~Flight posture (204 measurements): the mean body pose and joint positions over the flight phase. For each of sources (1)--(5), we considered 4, 8 or 16 final principal components, with and without the parsed-skill adjustment (30 candidates).
(6)~Ten engineered execution measurements (height, distance from the routine's centre, opening time, horizontal travel, minimum hip and knee angles, thigh angle, flight duration, and raw somersault and twist turns), standardised, with and without the skill adjustment (two candidates).
(7)~Frequency summaries (40 measurements): for four signals over a $\pm$25-frame window at 25 frames per second around the top of the flight (three entries of the global rotation matrix and the summed squared frame-to-frame change of all joint rotations), the peak frequency and its power, the power in six bands between 0 and 12.5~Hz, the spectral centroid and the spectral entropy; used standardised or reduced to 10, 16 or 32 principal components (four candidates). The skill adjustment regresses the measurements on one-hot indicators of the 81 parsed skills (direction, quarter somersaults, half twists and body position) by least squares on the fitting elements; skills absent from the fitting elements are not adjusted.

\textit{Missing and constant values.} The sources contain no missing values. Constant measurements (2 to 13 per source, for example the orientation relative to the top of the flight at the top itself) keep a unit scale in standardisation and therefore contribute zeros. Any non-finite value would be set to zero; none occurred.

\textit{Projection.} After a second standardisation on the fitting elements, every representation is centred on the coarse class with the shrunk mean of main Section~2.3 ($\kappa=5$). The target mean $\bar{t}$ is the mean over fitting routines. The generalised symmetric eigenproblem of Equation~(3) is solved with SciPy after symmetrising $\mathbf{M}$ and $\mathbf{C}$ and adding $\epsilon\,\mathrm{tr}(\mathbf{C})\mathbf{I}/d$ with $\epsilon=10^{-3}$; the eigenvectors of the three, five or eight smallest eigenvalues form $\mathbf{P}$.

\textit{Readouts.} Ridge regressions use scikit-learn's \texttt{RidgeCV} with an intercept, 13 penalties spaced logarithmically from $10^{-2}$ to $10^{4}$ and its efficient leave-one-out criterion. The inputs (counts, tariff, context indicators and token summaries) are not standardised. Means over a routine's elements divide by $\max(N_v,1)$, which never fell below one.

\subsection{Reference-model comparison settings}

The reference-based comparisons used alternative reference-selection and grouping procedures.
Content-adjusted selection ranked training routines using official totals relative to out-of-fold content-only predictions. Random-reference comparisons drew reference elements at random within each group, while the pooled-memory comparison omitted element-group separation.
Learned-group comparisons used clustering of training element tokens, followed by balanced assignment and temporal smoothing. These clusters represent similarities between whole-element descriptors and are not verified sub-phases within individual elements.
The matched comparisons used the representation and settings selected for the full reference model rather than independently optimising each comparator.

\textit{Content-adjusted references.} Within a training set, a five-fold athlete-grouped split of the training routines (seeded by the model's seed) gives each training routine a content-only prediction from a ridge model fitted on the other four folds. Routines are ranked by the official total minus this prediction, and the top fraction supplies the references.

\textit{Random references.} Each group's memory holds training elements of that group drawn at random, as many as the score-based rule would have selected for the group (at least one), so the memory size is matched but scores play no part. The pooled-memory comparison uses all reference elements as one memory for every group.

\textit{Learned motion groups.} $K\in\{4,6,8\}$ group centres come from $k$-means (ten initialisations) on the training tokens. Tokens are assigned by balanced optimal transport (Sinkhorn iterations in the log domain, 100 iterations, entropic regularisation 0.05, squared Euclidean cost divided by its mean over the training tokens). The transport problem is solved once on the training tokens, and its dual potentials are kept fixed to assign every later token, so test tokens do not influence each other or the training assignments. Assignments are then smoothed along the element order of each routine by Viterbi decoding with a switching penalty of 2.

\textit{Reference selection and retrieval.} Only the final review branch, and the execution-based comparison condition in Table~3, rank routines within competition and round; the total-score conditions rank them over all training routines. In all conditions the selected routines are pooled, so retrieval is restricted by coarse class or learned group but not by competition or round. 
A class without reference elements falls back on the pooled memory for both its mean and its retrieval; this applied to 0.8\% of the final element-review ensemble's references. The consensus of the five models (points, identities, missing candidates and ties) is defined in Section~2.5.

\section{Simulated processing errors}
\label{sec:s_errors}

We evaluated the sensitivity of the revised video pipeline to controlled perturbations of extracted routine representations. All perturbations were applied to held-out inputs after model fitting and interval calibration on unperturbed data. The original broadcast videos were not modified.

Three perturbations were considered:
\begin{enumerate}
\item \textit{Missing elements.}
Each analysed element was independently removed with probability $0.10$, $0.20$, or $0.30$, retaining at least one analysed element per routine. Routine-content descriptors were recomputed from the remaining elements.
\item \textit{Motion-feature noise.} 
Gaussian noise was added to motion measurements with standard deviations of $0.25$, $0.50$, or $1.00$ times the corresponding training-feature standard deviation.
Noise was generated separately for each review model because the models could use
different motion representations.
\item \textit{Incorrect coarse classes.}
Predicted element classes were resampled with probabilities of $0.10$, $0.20$, or
$0.30$, using the training-class frequencies. This affected routine-content variables
and class-dependent processing. The same element-removal and class-replacement patterns
were used for the score-estimation and element-review branches.
\end{enumerate}

Fig.~\ref{fig:s_errors} reports the effects on score error, prediction-interval coverage, review availability, and selection overlap.
Selection overlap was evaluated only for routines receiving review under both clean
and perturbed conditions. Under element removal, these routines necessarily retained
the ten analysed elements required by the review gate. The resulting unchanged
selections therefore do not demonstrate robustness to missing elements.

\begin{figure}[!h]
\centering
\includegraphics[width=0.9\textwidth]
{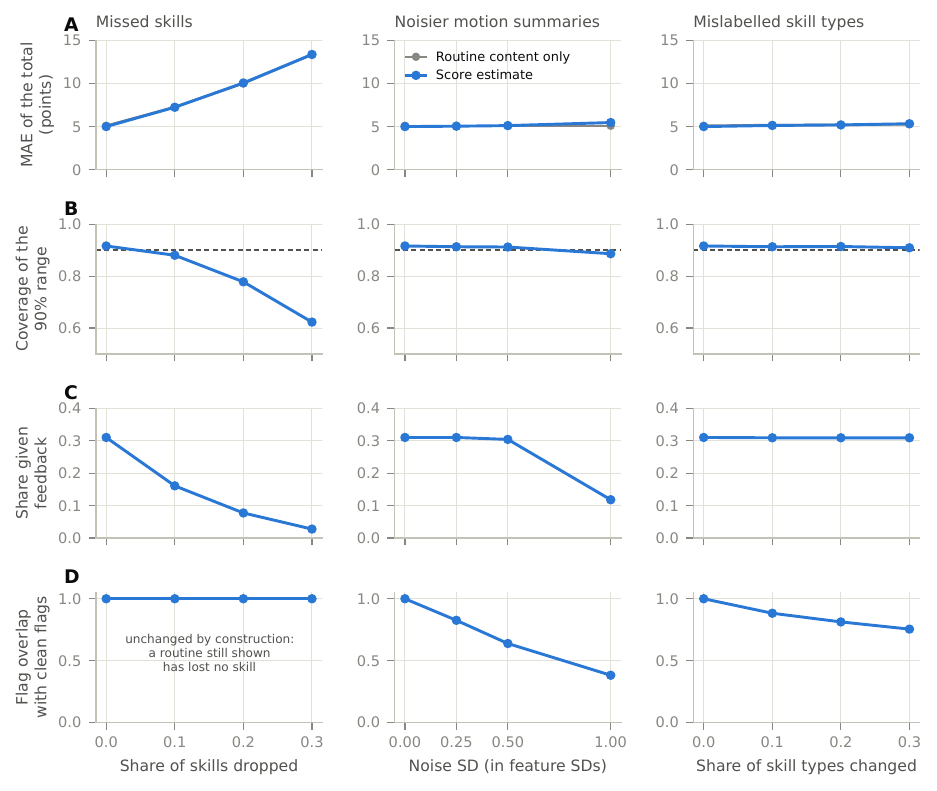}
\caption{Sensitivity to simulated processing errors on held-out athletes. Severity zero denotes clean
inputs.
(A) Mean absolute error of the score estimator and content-only baseline, fitted using
the proper-training subset of the interval-calibration experiment.
(B) Empirical coverage of nominal 90\% prediction intervals.
(C) Proportion of predictions receiving element review.
(D) Jaccard overlap of the three selected elements, restricted to routines receiving review under
both clean and perturbed conditions. The unchanged selections under element removal
are conditional on retaining the elements required by the review gate.}
\label{fig:s_errors}
\end{figure}

\textit{Realisations and seeds.} Each condition was drawn once per outer test fold, from a random generator seeded with the fold's base seed $s=1000r+f$, the severity level and the kind of error, giving 25 realisations per condition (five per routine). 
Element removal and class replacement used the same generator and training-class frequencies for the score estimator and the element-review ensemble, so they removed or relabelled the same elements; motion noise was drawn separately for each review model in its own representation.

\textit{Stage.} The perturbations were applied to the test routines' extracted representations after the candidate measurements had been built and after all models had been fitted and calibrated. Noise was added to the selected candidate measurements before the projection, with standard deviation equal to the severity times each measurement's standard deviation over the training elements. Element removal deleted analysed elements; parsed elements without descriptors were never removed. Class replacement always drew a different class, from the training-class frequencies with the original class excluded.

\textit{Recomputed quantities.} After removal, the element count, the class counts and the summed tariff of the routine content were reduced accordingly. After class replacement, the class counts, the class centring in the projection, the class memory used for deviations and retrieval, and the per-class deviation sums followed the new class; the approximate tariff and the per-skill adjustment inside the candidate measurements kept the parsed values. Deviation scales, novelty thresholds and interval widths kept their clean values. Fig.~\ref{fig:s_errors} and the numbers in main Section~3.8 come from the same runs.

\section{Additional controlled synthetic diagnostics}
\label{sec:s_synthetic}

The synthetic experiments examine a simplified attribution problem in which element identities, hidden element quality, and observed features are generated under known assumptions. These experiments are separate from the competition-video pipeline. They do not evaluate 3D motion reconstruction, automatic element parsing, or the final five-model review ensemble.

\subsection{Additional experimental settings}
The synthetic generator and analytic estimator are defined in Section 2.9 of the main manuscript. The experiments compare an analytic estimator trained using routine-level scores with baseline and oracle configurations. Oracle configurations differ in the information available to them. In particular, access to the true generating relationship is distinct from training using hidden element-quality labels. These configurations must therefore be interpreted separately.


Table~\ref{tab:s_synthetic} lists what each configuration uses. Further settings: in the analytic estimator, a type's centroid is the 10\% trimmed mean of its training features when it has at least five training elements and the plain mean otherwise, before shrinkage; the correction is $b_m=5\,s_m^2/K_m$, with $s_m^2$ the mean per-dimension variance of the type's $K_m$ training features; types absent from training take the overall mean. The naive baseline maps each element's distance $d_i$ to its plain-mean type centroid to $\exp(-d_i^2/2\ell^2)$, with $\ell$ the median training distance. The quality-supervised oracle fits an isotonic regression from $g_i$ (computed with the true centroids) to $q_i$ on the training elements.

The main experiment used seeds 0 to 14, with a new element bank, set of routines and train--test split for each. At $\beta=0$, the inverse mapping used by the true-link oracle is undefined. For this point in the coupling sweep only, the denominator was replaced by $10^{-9}$, producing binary quality estimates. The resulting Spearman correlations ranged from $-0.02$ to $0.00$ across the three realisations (seeds 0--2), consistent with chance-level ranking because the generated features contain no information about hidden quality at $\beta=0$.

\begin{table}[h!]
\centering
\caption{Information used by each synthetic configuration. All configurations see the element types, features and difficulties of the test routines; test routine scores are used only to compute errors.}
\label{tab:s_synthetic}
\footnotesize
\begin{tabular}{>{\raggedright\arraybackslash}p{0.2\textwidth}>{\raggedright\arraybackslash}p{0.35\textwidth}>{\raggedright\arraybackslash}p{0.35\textwidth}}
\toprule
Configuration & Training information & Generating information \\
\midrule
Naive baseline & Element types and features & None \\
Analytic estimator & Element types, features, difficulties and routine scores & None \\
True-link oracle & None (no fitting) & True centroids, $\sigma_0$ and $\beta$ \\
Quality-supervised oracle & Hidden qualities of the training elements & True centroids \\
\bottomrule
\end{tabular}
\end{table}

\subsection{Element-identity errors and rare types}
Fig.~\ref{fig:s_robustness} examines the sensitivity of local quality recovery to
element-identity mislabelling and unequal element-type frequencies. Under the tested settings, test-time identity corruption produced a larger deterioration than training-time corruption. These experiments altered the generated element identities rather than adding noise to motion features. When element-type frequencies became more unequal, the overall instance-weighted quality correlation changed relatively little, while performance for rare element types deteriorated. These findings illustrate how aggregate quality-recovery measures can conceal poor performance for infrequent types. They concern the generated population and do not establish corresponding error rates in competition videos.

\begin{figure}[t]
\centering
\includegraphics[width=0.95\textwidth]
{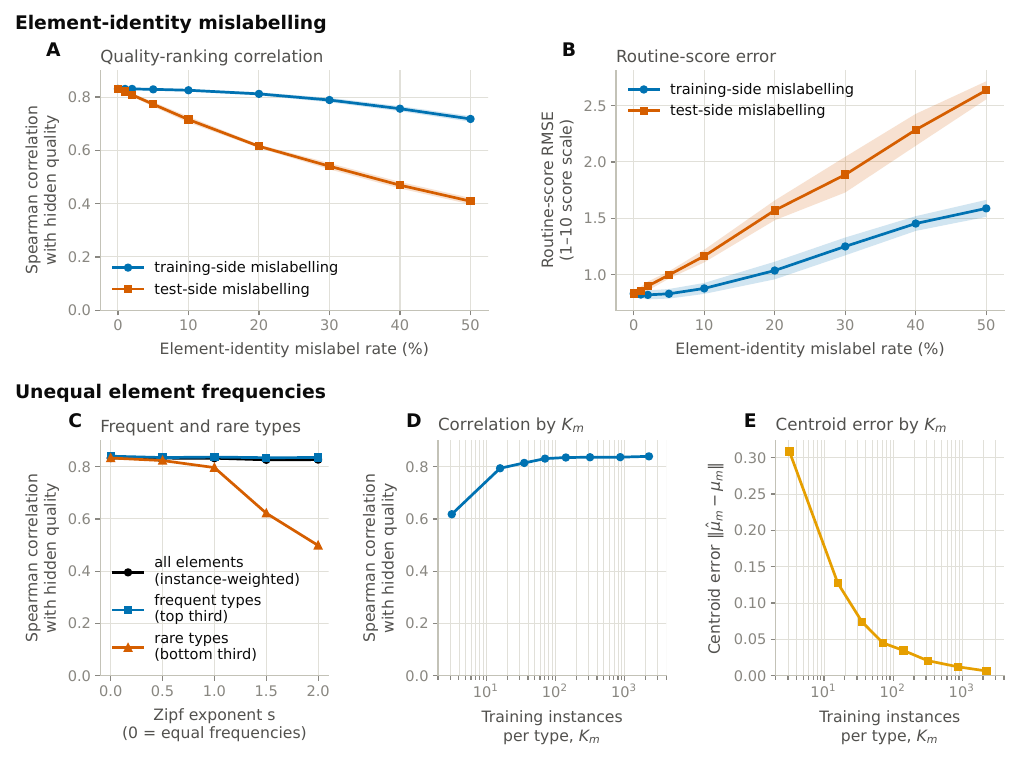}
\caption{
Synthetic sensitivity to element-identity errors and unequal element frequencies.
(A,B) Quality-ranking correlation and routine-score error under training-side or test-side
element-identity mislabelling; mean and $\pm$1 standard deviation over five realisations. 
(C) Overall, frequent-type and rare-type quality correlations as the Zipf exponent s increases (values pooled over five realisations).
(D,E) Quality correlation and centroid-estimation error against element training
frequency, pooled over all $s$ and realisations. These diagnostics concern generated features and identities, not reconstructed video motion.
}
\label{fig:s_robustness}
\end{figure}

Both diagnostics used 100 element types, routines of 5--12 elements, 1500 routines per realisation (1125 training, 375 test), $\beta=2$ and the analytic estimator. In the mislabelling experiments, each element's type was replaced with probability $p\in\{0,1,2,5,10,20,30,40,50\}\%$ by one of the other 99 types, chosen uniformly, so a replacement never returned the original type. Features and scores were unchanged, but the model used the difficulty of the wrong type. Training-side mislabelling corrupted the training routines and evaluated on clean test routines; test-side mislabelling fitted on clean training routines and corrupted the test routines. Five realisations (seeds 0 to 4) were run; lines are means and shaded bands $\pm$1 standard deviation across realisations. At 50\% mislabelling, the quality correlation was 0.72 for training-side and 0.41 for test-side corruption (0.83 without corruption).

In the frequency experiments, element types were drawn with probabilities proportional to $m^{-s}$ for $s\in\{0,0.5,1,1.5,2\}$. In each realisation, rare types were the 33 types with the fewest training elements and frequent types the 34 with the most. Correlations were computed on test elements pooled over the five realisations, so these panels have no bands. As $s$ rose from 0 to 2, the correlation for rare types fell from 0.83 to 0.50, while the overall correlation stayed at 0.83. At $s=2$ the rare group contained only 70 test elements over all realisations, and on average 19.6 of the 100 types did not occur in training. The panels by training frequency pool all values of $s$ and all realisations; correlations are shown for bins with at least 30 test elements and centroid errors for bins with at least three types, and the lowest bin (1 to 10 training elements) is drawn at 3.2.
\fi

\end{document}